\documentclass[fleqn,12pt]{wlpeerj}
\usepackage[T1]{fontenc}
\usepackage{ragged2e}
\usepackage[authoryear,round]{natbib}
\AddToHook{env/thebibliography/begin}{\interlinepenalty=10000}
\usepackage{textcomp,array,xurl,adjustbox,placeins,needspace}
\usepackage{tikz}
\usetikzlibrary{arrows.meta,positioning,calc}
\usepackage[hidelinks]{hyperref}
\makeatletter
\newcommand{\namedlabel}[2]{\phantomsection\def\@currentlabelname{#2}\label{#1}}
\makeatother
\hypersetup{pdftitle={MSS-Trans-Net: Multitask semi-supervised learning with transformer-based network for breast cancer diagnosis in ultrasound scans},pdfauthor={Mehreen Kanwal; Yunsik Son}}
\microtypesetup{protrusion=false}
\newcommand{\modelcite}[2]{\parbox[t]{3.0cm}{\raggedright #1\\{\footnotesize\citep{#2}}}}
\title{MSS-Trans-Net: Multitask semi-supervised learning with transformer-based network for breast cancer diagnosis in ultrasound scans}
\author[1]{Mehreen Kanwal}
\author[1]{Yunsik Son}
\affil[1]{Department of Computer Science and Artificial Intelligence, Dongguk University, 30, Pildong-ro 1-gil, Jung-gu, Seoul 04620, Republic of Korea}
\corrauthor[1]{Yunsik Son}{sonbug@dongguk.edu}
\begin{abstract}
\textbf{Background.} Breast ultrasound lesion analysis is complicated by speckle, low contrast, and variable lesion morphology, and most deep learning methods treat lesion segmentation and diagnostic classification as separate problems.

\textbf{Methods.} We propose MSS-Trans-Net, a segmentation-prioritized multitask framework that couples label-free appearance learning with lesion-level and image-level supervision. A shared hybrid convolutional neural network (CNN)--transformer encoder feeds four branches: masked-image reconstruction, lesion segmentation, diagnostic classification, and auxiliary relative-area regression. Self-supervised learning (SSL) first adapts ImageNet-initialized features by reconstructing masked patches of training images with annotations withheld, including normal images. Semi-supervised multitask learning (SML) then optimizes all four branches jointly, with segmentation as the primary objective and reconstruction retained as an auxiliary signal. The framework is compared with 15 locally trained segmentation baselines and an adapted SSMT-Net on the Breast Ultrasound Images (BUSI) dataset under five-fold evaluation with shared test partitions, supported by component ablation and an unmasked-reconstruction control. Cross-dataset behavior is examined on a patient-disjoint BUS-BRA test set under direct transfer, limited-target fine-tuning, and full target training.

\textbf{Results.} MSS-Trans-Net achieves the highest mean overlap among the compared methods on BUSI and under full BUS-BRA training, reaching 86.42\% and 92.59\% Dice similarity coefficient, respectively, alongside 97.44\% three-class accuracy on BUSI. Each ablation step improves segmentation, masked reconstruction outperforms its unmasked control, and BUSI-trained models achieve the strongest overlap without target training.

\textbf{Conclusions.} These results suggest that coordinating appearance, extent, and diagnostic learning can improve breast ultrasound lesion delineation and cross-dataset generalization.
\end{abstract}

\begin{document}\raggedbottom\RaggedRight\maketitle\thispagestyle{empty}
\section*{Introduction}
\namedlabel{sec:intro}{Introduction}

\begin{figure}[tbp]
\centering\begingroup
\setlength{\tabcolsep}{1pt}
\renewcommand{\arraystretch}{0}
\newcommand{\challengewidth}{0.195\linewidth}
\definecolor{lesiongreen}{RGB}{0,237,104}
\definecolor{lesionred}{RGB}{255,52,52}
\tikzset{lesion boundary/.style={draw=lesionred,line width=0.75pt,
  line cap=round,line join=round}}
\newcommand{\lesionarrow}[4]{%
  \draw[-{Stealth[length=3.8pt,width=3.8pt]},draw=lesiongreen,
    line width=0.9pt,line cap=round,shorten >=0.4pt] (#1,#2) -- (#3,#4);}
\newcommand{\challengepanel}[2]{%
  \begin{tikzpicture}[baseline=(image.south)]
    \node[anchor=south west,inner sep=0,outer sep=0] (image) at (0,0)
      {\includegraphics[width=\challengewidth]{#1}};
    \begin{scope}[x={(image.south east)},y={(image.north west)}]
      \clip (0,0) rectangle (1,1);
      #2
    \end{scope}
  \end{tikzpicture}}
\begin{tabular}{@{}ccccc@{}}
\challengepanel{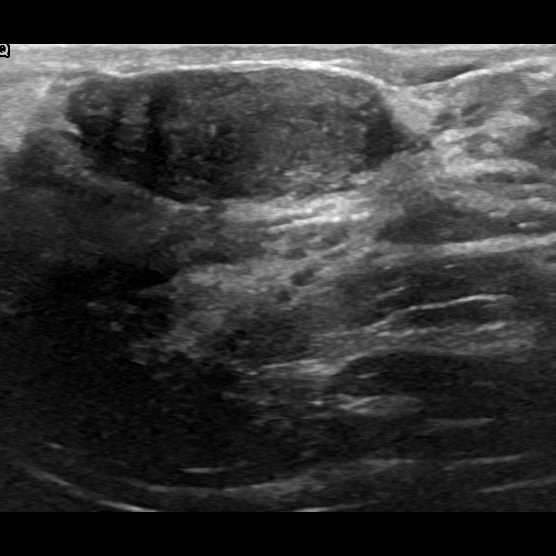}{%
  \lesionarrow{0.866727}{0.768885}{0.716727}{0.768885}
  \lesionarrow{0.463129}{0.487590}{0.463129}{0.637590}
  \lesionarrow{0.020000}{0.824640}{0.117806}{0.824640}
  \lesionarrow{0.385791}{0.980000}{0.385791}{0.883993}} &
\challengepanel{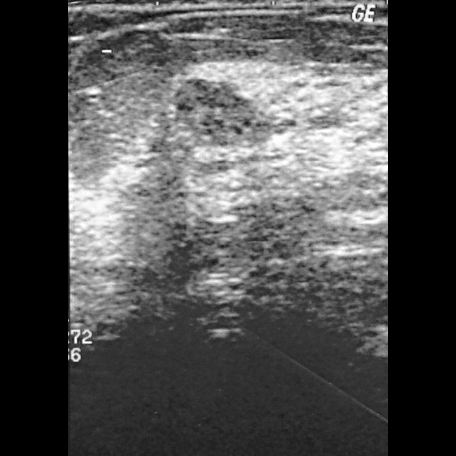}{%
  \lesionarrow{0.741009}{0.731360}{0.591009}{0.731360}
  \lesionarrow{0.230482}{0.777412}{0.380482}{0.777412}} &
\challengepanel{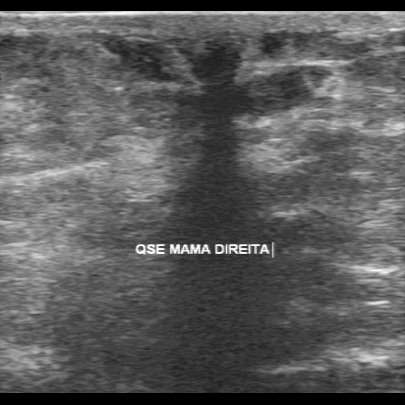}{%
  \lesionarrow{0.968519}{0.820988}{0.818519}{0.820988}
  \lesionarrow{0.380556}{0.545405}{0.455556}{0.675309}
  \lesionarrow{0.204429}{0.980000}{0.250617}{0.900000}} &
\challengepanel{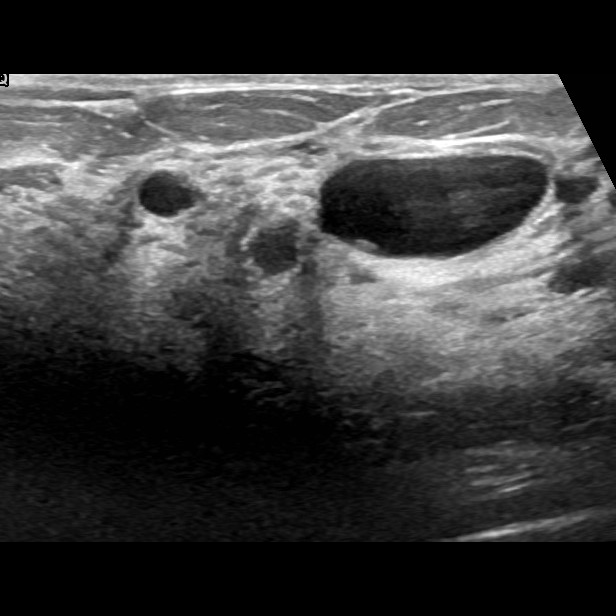}{%
  \lesionarrow{0.980000}{0.703734}{0.898539}{0.703734}
  \lesionarrow{0.464773}{0.482921}{0.539773}{0.612825}
  \lesionarrow{0.479383}{0.861235}{0.554383}{0.731331}
  \lesionarrow{0.263799}{0.500162}{0.263799}{0.650162}} &
\challengepanel{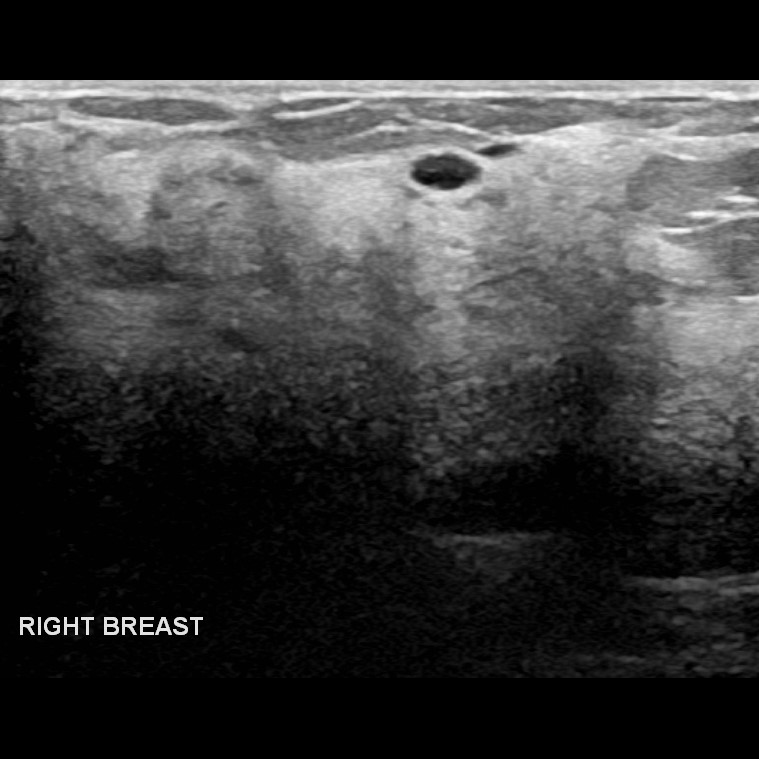}{%
  \lesionarrow{0.580369}{0.599012}{0.580369}{0.749012}} \\
\end{tabular}
\endgroup

\caption{Illustrative breast lesion appearances from BUSI and BUS-BRA~\citep{aldhabyani2020busi,gomez2024busbra}: (a) heterogeneous internal texture, (b) low-contrast margins, (c) an irregular contour, (d) multiple annotated lesions, and (e) a small target. Top row: original images with green arrows indicating reference-mask boundaries (arrow count scales with relative reference-mask area; arrows are visual pointers, not size measurements). Bottom row: the same images with reference contours in red. Original aspect ratios and intensities are retained, with black padding for alignment. Examples were selected manually to illustrate appearance variation and are not model predictions or a performance sample. Images are modified from the third-party BUSI~\citep{aldhabyani2020busi} and BUS-BRA~\citep{busbrarecord} datasets; source links, license terms, and the individual files reproduced are listed in \nameref{sec:imagesources}.}
\label{fig:challenges}
\end{figure}

Breast cancer remains a major global health burden, with an estimated 2.3 million new cases and 670,000 deaths among women worldwide in 2022~\citep{kim2025burden}. Other researchers have examined how data science, mobile health technologies, and large language models can support disease management and clinical decision-making~\citep{latif2020leveraging,latif2018mobile,phongpreecha2026large}. Timely diagnosis requires reliable interpretation of lesion appearance and extent. Ultrasound offers accessible imaging without ionizing radiation, but speckle, low contrast, and acquisition-dependent appearance complicate automated interpretation~\citep{jiao2024usfm,kang2024deblurring}, and small targets, heterogeneous texture, irregular margins, and multiple lesions challenge precise localization (Fig.~\ref{fig:challenges}). A computational framework should therefore connect lesion delineation with diagnostic information across this range of appearances. Deep learning has also been applied to related ultrasound tasks, including thyroid nodule segmentation~\citep{farooq2025gdssa,farooq2025anatomy} and Internet of Medical Things (IoMT)-integrated sonography~\citep{usman2024intelligent}.

Conventional deep learning for breast ultrasound learns associations between image appearance and annotated diagnostic categories or lesion masks~\citep{fujioka2020review,fu2026survey}. Convolutional neural networks (CNNs) and transformers learn texture, margin, morphology, and spatial-context features by minimizing prediction errors against expert labels. These models learn image representations, but their fully supervised training signal is defined by annotated endpoints. They lack an explicit objective for recovering image content independently of labels, while separate task objectives need not coordinate lesion delineation, diagnosis, and relative extent. Other researchers have applied such networks to segmentation of brain tumors~\citep{ullah2022cascade,rehman2023selective}, lung nodules~\citep{usman2020volumetric,usman2023deha,usman2024meds,usman2025multi}, mandibular canals~\citep{usman2022dual}, teeth~\citep{kanwal2023mask}, and ischemic stroke lesions~\citep{usman2025stroke}. Supervised models have likewise been developed for COVID-19 detection~\citep{ullah2023densely}, brain MRI classification~\citep{ullah2020hybrid}, explainable cardiomegaly detection~\citep{lee2021evaluation}, and interpretable medical image classification~\citep{alwajih2026phog}, and deep learning has also been used for abnormal heartbeat detection~\citep{latif2018phonocardiographic} and speech emotion recognition~\citep{latif2018cross}.

Semi-supervised learning combines labeled and unlabeled images through pseudo-labels or teacher--student consistency under perturbations. These strategies have already been applied to breast ultrasound segmentation using uncertainty-guided teachers and pixel-relation consistency~\citep{farooq2023residual,zhang2025rabusseg}. However, their unlabeled-data objectives center on predicted masks or agreement between predictions. They do not explicitly require reconstruction of image appearance, and segmentation-focused formulations do not jointly learn diagnostic categories and lesion extent. Label-independent appearance learning and complementary breast analysis tasks therefore remain to be coordinated. Other researchers have also explored semi-supervised and multitask learning for diabetic retinopathy segmentation~\citep{ullah2023ssmd}, COVID-19 detection from chest X-rays~\citep{ullah2023mtss}, and knee osteoarthritis grading~\citep{farooq2023dc}.

Self-supervised learning (SSL) derives training targets from images themselves and is a key pretraining strategy for visual and ultrasound foundation models~\citep{he2022mae,jiao2024usfm}. Foundation-model representations have also been studied for retinal-image-based carotid atherosclerosis prediction~\citep{lee2025optimizing} and reliable dense prediction in medical image segmentation~\citep{khan2026legdino}. Masked reconstruction learns to recover hidden content from visible context, encouraging texture and spatial-structure representations without annotations. SSMT-Net~\citep{farooq2026ssmt} demonstrates the benefit of reconstruction pretraining followed by segmentation-prioritized multitask learning for thyroid ultrasound. However, it uses complete-image reconstruction without exploring masked pretraining, leverages additional unlabeled thyroid data, and supervises nodule segmentation, gland segmentation, and relative-size estimation. Its gland supervision is thyroid-specific, and diagnostic classification is absent. Its design consequently leaves unexamined masked reconstruction within an existing breast training partition followed by coordinated lesion, diagnostic, and relative-area learning.

\begin{figure}[tbp]
\centering
\includegraphics[width=\textwidth]{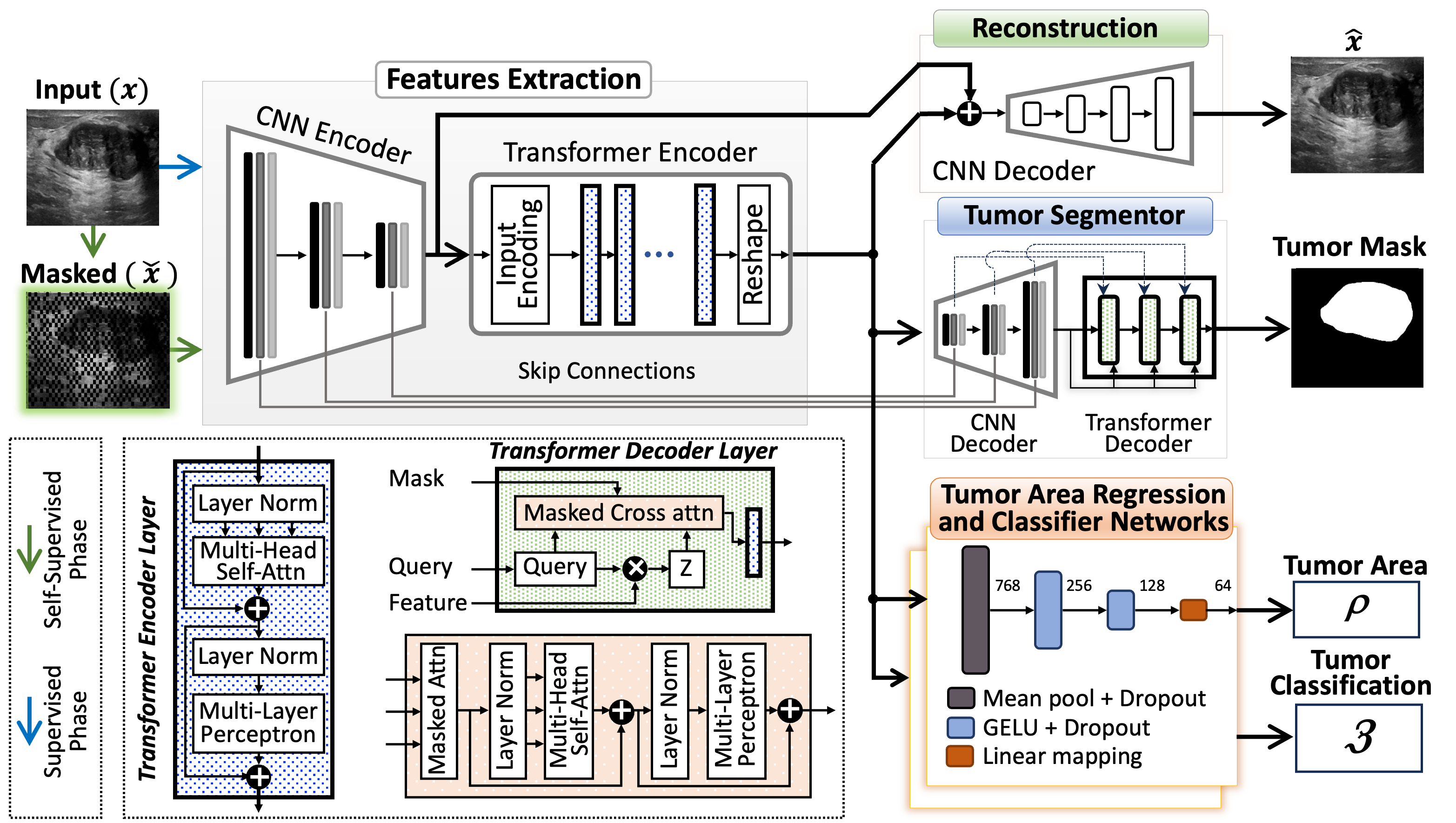}
\caption{Architecture of MSS-Trans-Net and its two training phases. A shared CNN--transformer encoder supplies a CNN reconstruction decoder, a segmentation branch combining CNN decoding with transformer refinement, and independent deep classification and relative-area regression heads. Encoder skip connections provide spatial detail to the segmentation decoder. The lower inset depicts encoder self-attention and the segmentation decoder's masked attention, self-attention, normalization, and feed-forward operations. Green arrows mark the SSL phase (encoder--reconstruction pathway only, masked optimization-training images, no annotations); blue arrows mark the semi-supervised SML phase (self-supervised reconstruction and three supervised branches). $\rho$ and $\mathcal{Z}$ denote the predicted relative lesion area and the diagnostic classification output (normal, benign, and malignant for BUSI). The example ultrasound image and lesion mask are modified from a third-party dataset image; its source link, license terms, and file name are listed in \nameref{sec:imagesources}.}
\label{fig:architecture}
\end{figure}

To address these gaps, MSS-Trans-Net combines masked-reconstruction SSL with semi-supervised multitask learning (SML) on a shared CNN--transformer representation (Fig.~\ref{fig:architecture}). Starting from ImageNet weights, SSL trains only the encoder--reconstruction pathway on Breast Ultrasound Images (BUSI) optimization-training images, including normal images, without annotations or an additional unlabeled collection. These weights initialize SML, which jointly trains reconstruction, segmentation, classification, and auxiliary relative-area regression, prioritizing segmentation. Classification supplies diagnostic semantics, and lesion masks provide area targets without gland annotations, coordinating appearance, boundaries, diagnosis, and relative extent within the same training partition. The main contributions are:
\begin{samepage}\begin{itemize}
\item A unified CNN--transformer framework combining reconstruction, lesion segmentation, diagnostic classification, and auxiliary relative-area regression on shared features, with CNN decoding and transformer refinement for lesion delineation.
\item A breast-specific extension of reconstruction-first multitask learning that uses masked SSL within each BUSI training partition, retains reconstruction during segmentation-prioritized SML, and integrates diagnostic classification with mask-derived relative-area supervision. An unmasked-reconstruction control and an adapted SSMT-Net~\citep{farooq2026ssmt} comparison examine this extension under common evaluation conditions.
\item An evaluation combining five-fold BUSI comparison with 15 segmentation baselines and an adapted SSMT-Net (Table~\ref{tab:busi_local}), component and reconstruction-control analyses, fixed-test BUS-BRA zero-shot transfer, limited-target adaptation and complete full-target training, published BUSI context (Table~\ref{tab:busi_published}), and qualitative contour and attribution analysis.
\end{itemize}\end{samepage}

\section*{Related Work}
\namedlabel{sec:related}{Related Work}
\subsection*{Segmentation Architectures}
Convolutional skip connections and transformer context modeling address different aspects of dense prediction. UNet++~\citep{zhou2020unetpp} redesigns skip connections as nested, densely connected pathways with deep supervision, reports gains across several encoder backbones, and shows that the decoder can be pruned, so decoder design, encoder choice, and training protocol are separable factors. The expanded TransUNet~\citep{chen2024transunet} study considers transformer placement in both encoding and decoding; MSS-Trans-Net combines hybrid CNN--transformer encoding with CNN decoding and transformer-based segmentation refinement (Fig.~\ref{fig:architecture}). PraNet~\citep{fan2020pranet} uses reverse-attention refinement, and EMCAD~\citep{rahman2024emcad} emphasizes efficient multiscale convolutional attention decoding. Other researchers have proposed lightweight segmentation networks for IoT and edge devices~\citep{iqbal2024ldmres} and image source-agnostic pipelines for computational pathology~\citep{usman2025her2}. Computational efficiency and robustness are likewise central in power electronic systems, where efficient and robust control strategies for motor drives have been studied~\citep{rehman2024critical,rehman2021optimal,rehman2022computationally,ryu2021comparative,ryu2026robust}. Local implementations follow the configurations in their authors' papers or repositories and use the same evaluation partitions; sequential ablation varies the proposed training components.

\subsection*{Masked Reconstruction for Representation Learning}
Models Genesis~\citep{zhou2021genesis} explores restoration-based representation learning in medical imaging, and masked autoencoders (MAE)~\citep{he2022mae} encode visible tokens only and reconstruct with a lightweight decoder in an asymmetric encoder--decoder design. Our reconstruction branch differs in two respects: the shared hybrid encoder processes the full masked image, and the masking ratio of approximately 30\%, selected on development validation, is lower than MAE's 75\%; as in MAE, the loss is computed on hidden patches only (\nameref{sec:recon}). In ultrasound, USFM~\citep{jiao2024usfm} applies spatial--frequency masked image modeling across multiple organs, deblurring masked modeling~\citep{kang2024deblurring} adapts reconstruction to ultrasound-specific appearance, and BUS-M2AE~\citep{yu2025busm2ae} applies multiscale masked pretraining to breast ultrasound classification and segmentation. These foundation-model approaches rely on a separate ultrasound pretraining collection, whereas our source-domain SSL phase uses only the BUSI optimization-training images of each fold. Independent full-target training uses only the BUS-BRA optimization-training pool, as described in \nameref{sec:setup}. Deblurring masked image modeling has also been applied to thyroid nodule segmentation~\citep{farooq2025mim}, and other researchers have used generative and reconstruction networks for motion correction in multishot MRI~\citep{usman2020retrospective,latif2018automating}, accelerated MRI reconstruction~\citep{usman2025complex}, and autoencoder-based facial expression recognition~\citep{usman2017facial}.

\subsection*{Multitask Ultrasound Learning}
Joint segmentation and classification in breast ultrasound has precedent: Zhou et al. couple the two tasks in 3D automated breast ultrasound~\citep{zhou2021abusmtl}, Chowdary et al. propose a multitask breast ultrasound framework~\citep{chowdary2022multitask}, and SaTransformer links them through semantic interaction~\citep{bs2}. Kang et al. add intra- and inter-task consistency for thyroid segmentation and classification~\citep{kang2022consistent}. Our implementation uses shared features and a weighted objective without an explicit consistency term, so agreement between the predicted mask and the predicted category or area is not enforced. Multitask learning with adversarial and variational autoencoders has also been reported for brain age estimation~\citep{usman2026,rehman2026,kanwal2026deeply}, and other researchers have used deep learning for opportunistic cardiovascular risk screening from routine CT scans and chest radiographs~\citep{rehman2025opportunistic,rehman2026chest}. Beyond medical imaging, disturbance-rejecting and model predictive control strategies have been developed for inverters and converters~\citep{basit2021robust,nguyen2021improved,rehman2024improved,rehman2023state}.

SSMT-Net~\citep{farooq2026ssmt} is the closest precedent. It uses the same R50--ViT-B/16 hybrid encoder with CNN and transformer decoders, trains in two phases (unsupervised reconstruction that also draws on additional unlabeled thyroid images, hence its semi-supervised designation, followed by joint optimization of reconstruction and supervised tasks), retains reconstruction as an auxiliary loss in the multitask phase, and assigns the dominant loss coefficient to nodule segmentation alongside gland segmentation and relative nodule-size estimation. MSS-Trans-Net develops this two-phase, segmentation-dominant principle for breast ultrasound. It differs in pretext task and supervised targets: source pretraining reconstructs randomly masked patches within each BUSI optimization-training fold; image-level classification over normal, benign, and malignant categories replaces the gland-specific task; and relative-area supervision is derived from the breast lesion mask. The breast-data SSMT-Net comparison and the unmasked-reconstruction control in Table~\ref{tab:busi_ablation} evaluate these configured approaches, while distinguishing the pretext comparison from the broader differences in task definitions and loss weighting.

Whether hybrid CNN--transformer encoding, masked reconstruction retained during segmentation-prioritized training, diagnostic classification, and an auxiliary relative-area target together benefit breast lesion delineation and transfer across datasets remains open; MSS-Trans-Net examines this under a common evaluation protocol through sequential ablation and cross-data transfer to BUS-BRA.
\section*{Materials and Methods}\namedlabel{sec:materials}{Materials and Methods}
\subsection*{Proposed Method}
\namedlabel{sec:method}{Proposed Method}
MSS-Trans-Net integrates a shared CNN--transformer encoder with reconstruction, segmentation, diagnostic-classification, and relative-area regression branches (Fig.~\ref{fig:architecture}). Training comprises an SSL phase of masked-image reconstruction on optimization-training images, with annotations withheld, followed by a semi-supervised multitask (SML) phase that combines self-supervised reconstruction with supervised segmentation, classification, and relative-area regression under a segmentation-prioritized objective. This procedure is applied within each BUSI fold and independently to the BUS-BRA training pool in the full-target experiment.

\subsubsection*{Problem Formulation and Training Overview}
Let $\mathcal{D}_{\mathrm{tr}}=\{(x_i,y_i,c_i)\}_{i=1}^{N_{\mathrm{tr}}}$ denote the optimization-training partition (\nameref{sec:setup}), which excludes validation and test images, where $x_i$ is an ultrasound image, $y_i$ is its binary lesion mask (the pixelwise union of multiple reference masks; empty for normal BUSI images), and $c_i$ is its image-level diagnostic category. BUSI contains normal, benign, and malignant categories; the BUS-BRA configuration uses benign and malignant. The relative-area target is derived from the original-resolution mask:
\begin{equation}
 a_i=100\frac{\sum_{p\in\Omega_i}y_i(p)}{|\Omega_i|},\qquad
 t_i=\log(1+a_i),
 \label{eq:area}
\end{equation}
where $\Omega_i$ is the original image grid, $a_i$ is foreground occupancy in percent, and $t_i$ is the regression target. Computing area before resizing preserves the original mask-derived proportion, which the implemented flips and right-angle rotations also preserve; the target quantifies relative lesion extent within an image, not physical diameter, calibrated area, or volume; because it varies with acquisition depth, zoom, and field of view, it is not a property of the lesion itself and serves only as an auxiliary regularizer, not as a measurement output.

During SSL only the images $\{x_i\}$ are used: the reconstruction loss on randomly masked images updates only the shared encoder and reconstruction decoder, so masks, diagnostic labels, and area targets do not enter this phase~\citep{zhou2021genesis,he2022mae,kang2024deblurring}. BUSI SML starts from the SSL encoder and reconstruction weights and jointly optimizes the encoder and all four branches: an unmasked training image supplies segmentation, classification, and area supervision, and a masked view supplies the reconstruction term through the same encoder~\citep{chowdary2022multitask,farooq2026ssmt}. Phase schedules, checkpoint selection, and the BUS-BRA trainability settings are given in \nameref{sec:setup}.

\subsubsection*{Shared CNN--Transformer Encoder}
Breast ultrasound analysis requires local texture and boundary cues together with broader spatial context, so the shared encoder follows the hybrid strategy of TransUNet~\citep{chen2021transunet,chen2024transunet}: a CNN extracts spatial features that retain local structure, and a transformer models image-wide interactions among their embedded locations. Inputs are $224\times224$ RGB images normalized with ImageNet channel statistics (\nameref{sec:setup}). The R50--ViT-B/16 configuration supplies a $14\times14$ feature grid; projection to width 768 and positional encoding yield 196 spatial tokens. The transformer encoder comprises 12 blocks with 12 attention heads and feed-forward width 3072, each applying layer normalization, multihead self-attention, and a multilayer perceptron with residual connections (Fig.~\ref{fig:architecture}). The resulting representation for image $i$ is $H_i\in\mathbb{R}^{196\times768}$. The encoder combines ResNet-50~\citep{he2016resnet} and the base vision transformer~\citep{dosovitskiy2021vit}, initialized from the ImageNet-pretrained hybrid weights distributed with TransUNet~\citep{transunetcode}. On BUSI, these features are adapted through reconstruction during SSL and further fine-tuned during SML.

\subsubsection*{Masked-Image Reconstruction Branch}
\namedlabel{sec:recon}{Masked-Image Reconstruction Branch}
Masked reconstruction encourages the encoder to infer missing appearance from visible context without diagnostic or pixel-level annotations~\citep{he2022mae,kang2024deblurring}. Each augmented $224\times224$ training image is partitioned into a $14\times14$ grid of $16\times16$ patches, and a random set of 59 of the 196 patches is hidden (approximately 30\% masking, a ratio selected on the development validation partition), independently of lesion masks and class labels. The same geometric transformation is applied to the reconstruction input and clean target before masking, so the target remains spatially aligned with the corrupted input.

The masked image itself, rather than only its visible tokens as in MAE~\citep{he2022mae}, passes through the shared encoder, and its spatially arranged features feed the CNN reconstruction decoder (Fig.~\ref{fig:architecture}), which progressively recovers image resolution and predicts RGB intensities against the clean-image target in $[0,1]$. For image $i$ in a minibatch of $B$ images, let $\mathcal{M}_i$ denote the hidden patch indices, and let $x_{ik},\hat x_{ik}\in\mathbb{R}^{768}$ denote the clean and reconstructed RGB patch vectors, each holding the $16\times16\times3=768$ intensity values of patch $k$ (the equality with the transformer width is coincidental). Reconstruction is optimized using
\begin{equation}
 \mathcal{L}_{\mathrm{rec}}=
 \frac{\sum_{i=1}^{B}\sum_{k\in\mathcal{M}_i}
       \|\hat x_{ik}-x_{ik}\|_2^2}
      {768\sum_{i=1}^{B}|\mathcal{M}_i|}.
 \label{eq:rec}
\end{equation}
The loss is the mean squared intensity error over hidden patches only, so visible pixels alone cannot satisfy the objective.

\subsubsection*{CNN--Transformer Segmentation Branch}
The segmentation branch combines spatial recovery through CNN decoding with contextual refinement through transformer decoding (Fig.~\ref{fig:architecture}). Skip connections transmit multiresolution encoder features to the CNN decoder, following U-Net~\citep{ronneberger2015unet} and TransUNet~\citep{chen2021transunet,chen2024transunet}, so that upsampling and fusion recover boundaries and small details that may be attenuated in the compact encoder representation.

The transformer decoder follows TransUNet's~\citep{chen2024transunet} query-based, coarse-to-fine refinement: learnable queries interact with CNN decoder features to produce an initial coarse mask. At each refinement step, the preceding predicted mask restricts cross-attention to its predicted foreground region; updated queries then undergo self-attention and feed-forward processing with layer normalization and residual connections (decoder inset), with multiscale CNN features providing localization cues. The decoder's attention mask derives from its own preceding prediction, not from the randomly hidden reconstruction patches, and the same prediction-guided refinement is used in training and inference, without requiring reference masks as decoder inputs. The final refined queries are projected against spatial decoder features to obtain the foreground probability map $s_i$ at the input resolution; a 0.5 threshold gives the binary mask used for evaluation.

\subsubsection*{Deep Classification and Relative-Area Heads}
The classification and area heads use the mean-pooled encoder representation $\bar h_i=196^{-1}\sum_{k=1}^{196}H_{i,k}$, with $\bar h_i\in\mathbb{R}^{768}$, where $H_{i,k}$ is the $k$-th token row of $H_i$. Each head has independent parameters and the configuration in Fig.~\ref{fig:architecture}: successive feature widths 256, 128, and 64, with GELU and dropout (probability 0.2) after the 256- and 128-dimensional stages, a linear projection to 64 features, and a task-specific linear readout. The BUSI classifier produces three logits for normal, benign, and malignant; softmax yields the diagnostic probabilities $p_{\mathrm{N}}$, $p_{\mathrm{B}}$, and $p_{\mathrm{M}}$, labeled $\mathcal{Z}$ in Fig.~\ref{fig:architecture}. BUS-BRA evaluation distinguishes benign from malignant; the zero-shot decision and probability mapping are specified in \nameref{sec:setup}.

The area head produces a scalar $\hat t_i$ trained against the log-transformed target in \eqref{eq:area}, an auxiliary objective that encourages features related to dimensionless lesion occupancy and acts as an image-level regularizer complementing segmentation and classification. The output is converted to relative area using
\begin{equation}
 \hat a_i=\exp\!\left[\operatorname{clip}(\hat t_i,0,\log 101)\right]-1.
 \label{eq:inverse}
\end{equation}
This bounds the reported percentage to $[0,100]$; $\hat a_i$ is the output labeled $\rho$ in Fig.~\ref{fig:architecture} and is obtained from the independent regression head rather than from the predicted segmentation's pixel count. Because the target in \eqref{eq:area} is a deterministic function of the reference mask, this head requires no annotation beyond the segmentation labels; the accuracy of its scalar output is not evaluated in this study (\nameref{sec:discussion}).

\subsubsection*{Segmentation-Prioritized Multitask Objective}
Because lesion boundaries in ultrasound can be difficult to distinguish from surrounding tissue, the segmentation objective emphasizes local foreground transitions with boundary-weighted binary cross-entropy (BCE) and weighted intersection-over-union (IoU), following the PraNet structure loss~\citep{fan2020pranet}. For reference mask $y$ and foreground probabilities $s$, the spatial weight and segmentation loss are
\begin{equation}
 w(p)=1+5\left|\operatorname{AvgPool}_{31\times31}(y)(p)-y(p)\right|,
 \label{eq:boundaryweight}
\end{equation}
\begin{align}
 \mathcal{L}_{\mathrm{seg}}={}&
 \frac{\sum_p w(p)\operatorname{BCE}(s(p),y(p))}{\sum_p w(p)}\nonumber\\
 &+1-\frac{\sum_p w(p)s(p)y(p)+1}
 {\sum_p w(p)[s(p)+y(p)-s(p)y(p)]+1}.
 \label{eq:seg}
\end{align}
Sums run over the pixels $p$ of the $224\times224$ training grid; the average pooling preserves the spatial size of $y$ so that $w$ is defined at every pixel~\citep{fan2020pranet}. BCE is evaluated on logits for numerical stability; the loss is averaged over images. Classification uses inverse-frequency weighted cross-entropy, $\mathcal{L}_{\mathrm{cls}}$, to account for class imbalance: class $c$ receives training-partition weight $\alpha_c=N_{\mathrm{tr}}/(C\,n_c)$, where $C$ is the number of diagnostic categories (three for BUSI) and $n_c$ is the training count of class $c$, and the minibatch loss is normalized by the sum of the observed class weights. Relative-area regression uses Smooth L1 loss on log-area:
\begin{equation}
 \mathcal{L}_{\mathrm{area}}=\frac{1}{B}\sum_{i=1}^{B}
       \operatorname{SmoothL1}(\hat t_i-t_i),
 \label{eq:arealoss}
\end{equation}
with transition point one. The log transformation reduces the target's dynamic range, and Smooth L1 limits the influence of large residuals compared with a purely quadratic penalty.

The phase-specific objectives are
\begin{align}
 \mathcal{L}_{\mathrm{SSL}}&=\mathcal{L}_{\mathrm{rec}},\label{eq:ssl}\\
 \mathcal{L}_{\mathrm{SML}}&=0.90\mathcal{L}_{\mathrm{seg}}
 +\frac{1}{30}(\mathcal{L}_{\mathrm{cls}}+
 \mathcal{L}_{\mathrm{area}}+\mathcal{L}_{\mathrm{rec}}).
 \label{eq:joint}
\end{align}
The semi-supervised SML phase combines one image-derived self-supervised task with three annotation-derived supervised tasks on the optimization-training partition. Its objective assigns coefficient 0.90 to segmentation and $1/30\approx0.0333$ to each remaining task; the coefficients sum to one and specify loss weighting rather than measured fractions of gradient contributions. The same coefficients are used in every experiment that trains the complete four-branch framework, including BUSI SML and both BUS-BRA target-training settings; a sensitivity analysis of this weighting is not reported. Which parameters each loss updates in the BUS-BRA settings is specified in \nameref{sec:setup}.

\subsubsection*{Inference}
At inference, a complete unmasked image passes through the shared encoder and the segmentation, classification, and area branches with dropout disabled, yielding a lesion mask, diagnostic probabilities, and an auxiliary relative-area estimate; reconstruction is not required. Neither diagnostic labels nor reference lesion masks are supplied.
\subsection*{Experimental Setup}
\namedlabel{sec:setup}{Experimental Setup}
Following the CLAIM reporting update~\citep{tejani2024claim}, this section specifies the data partitions, training protocol, checkpoint selection, metric definitions, and local comparator implementations.

\subsubsection*{Datasets and Evaluation Partitions}
BUSI, the Breast Ultrasound Images dataset~\citep{aldhabyani2020busi}, contains 780 images with reference masks: 437 benign, 210 malignant, and 133 normal. The images were acquired in 2018 from 600 female patients at Baheya Hospital for Early Detection and Treatment of Women's Cancer, Cairo, Egypt. The dataset is distributed by its authors on the Cairo University dataset page (\url{https://scholar.cu.edu.eg/?q=afahmy/pages/dataset}; archive \url{https://scholar.cu.edu.eg/Dataset_BUSI.zip}) and is described in the data article with DOI \href{https://doi.org/10.1016/j.dib.2019.104863}{10.1016/j.dib.2019.104863}; no repository accession number is assigned. Five-fold evaluation uses image-level splitting because patient identifiers were unavailable; patient-disjointness therefore could not be verified. Each outer fold holds out approximately 20\% of images for testing; the remaining 80\% development pool reserves 5\% for validation, giving approximately 76\% optimization training, 4\% validation, and 20\% testing (about 593, 31, and 156 images per fold).

One validation partition per fold serves both phases for hyperparameter development and checkpoint selection and is excluded from gradient updates in SSL and SML. Test images and results are not used to develop the model, choose hyperparameters, or select checkpoints. A new model is initialized for each outer fold, and both phases use only that fold's optimization-training images. Local comparators, A0--A4, and the A1$^{*}$/A3$^{**}$ controls follow the same partitioning and evaluation procedure.

Predictions are pooled across the five held-out folds, each image contributing once. Segmentation results use only the 647 lesion-bearing images (437 benign and 210 malignant), pooled without stratification by diagnostic category; the 133 normal images participate in reconstruction and semi-supervised multitask training but are excluded from every reported BUSI segmentation metric. Three-class classification uses all 780 images. Segmentation standard deviations (SD) describe per-image variation in the pooled test predictions.

BUS-BRA contains 1,875 lesion-bearing images from 1,064 patients (1,268 benign, 607 malignant)~\citep{gomez2024busbra} and is used only for robustness and cross-data analysis. Version 1.0 is distributed through Zenodo~\citep{busbrarecord} (DOI \href{https://doi.org/10.5281/zenodo.8231412}{10.5281/zenodo.8231412}; archive \nolinkurl{BUSBRA.zip}) under the Creative Commons Attribution 4.0 International license (CC BY 4.0), with copyright held by the Program of Biomedical Engineering of the Federal University of Rio de Janeiro (PEB/COPPE-UFRJ, Brazil). A fixed patient-disjoint 20\% test partition is shared by every BUS-BRA setting; no patient in it appears in target training or validation, and there is no separate BUS-BRA five-fold evaluation; the exact per-class image and patient counts of this test partition and of the target training and validation pools are not reported.

Zero-shot segmentation evaluates each of the five BUSI fold models of every method separately on this test set, without target training or ensembling; the reported score is the mean of the five model-level averages over the target test images.

The zero-shot classifier retains its three BUSI outputs; the binary decision discards the normal probability and takes the larger of the benign and malignant probabilities. For the malignant receiver operating characteristic (ROC) curve, the score is renormalized over the benign and malignant probabilities $p_{\mathrm{B}}$ and $p_{\mathrm{M}}$:
\begin{equation}
 q_{\mathrm{M}}=\frac{p_{\mathrm{M}}}{p_{\mathrm{B}}+p_{\mathrm{M}}},
 \qquad q_{\mathrm{B}}=1-q_{\mathrm{M}}.
 \label{eq:binarymapping}
\end{equation}
BUS-BRA classification is evaluated as a benign--malignant task.

Limited-target fine-tuning uses 20\% of the remaining 80\% target development pool, i.e., roughly 16\% of BUS-BRA, or several hundred labeled images (exact count depends on the patient-level partition). Because this far exceeds a handful of examples, we say limited-target fine-tuning rather than few-shot learning, although figure panels for this setting retain the label \textit{few-shot}. Each of the five BUSI fold models is fine-tuned separately and evaluated on the common target test set. Full-target training uses the complete target development pool with pretrained initialization (ImageNet weights for MSS-Trans-Net) and no BUSI-trained weights.
In each target-training setting, 5\% of the available training pool is reserved for validation and excluded from optimization. Limited-target fine-tuning freezes the proposed encoder and trains all four branches with the original coefficients in \eqref{eq:joint}, without an additional target SSL phase. Each auxiliary objective then updates its own branch without updating the frozen encoder. Full-target training starts from ImageNet weights, without BUSI-trained weights, and applies the complete SSL--SML procedure to BUS-BRA optimization-training images. SSL updates only the encoder and reconstruction decoder without annotations; SML makes the encoder and all four branches trainable with the original loss coefficients. Validation images are excluded from gradient updates in both phases. All competing models' encoders remain trainable during full-target training.

\subsubsection*{Preprocessing and Augmentation}
For MSS-Trans-Net, both datasets use the following preprocessing and augmentation pipeline; competing models follow their authors' configurations. Images are loaded as RGB and scaled to $[0,1]$, then resized with bilinear interpolation; masks are resized with nearest-neighbor interpolation to preserve discrete labels. The proposed model takes $224\times224$ inputs, with ImageNet channel normalization applied in the model wrapper. During training, horizontal and vertical flips are applied independently with probability 0.5, followed by a rotation sampled uniformly from $0^\circ$, $90^\circ$, $180^\circ$, and $270^\circ$, all synchronized between image and mask. No ultrasound-specific noise augmentation is used in the primary experiments.

\subsubsection*{Training Protocol}
\namedlabel{sec:protocol}{Training Protocol}
Within each BUSI fold, the proposed model starts from ImageNet-pretrained R50--ViT-B/16 weights~\citep{transunetcode} and is trained in two phases.

\textit{SSL phase:} Optimization-training images from all three categories, including normal images, are masked without annotations as in \nameref{sec:recon}, and only \eqref{eq:ssl} is optimized (\nameref{sec:method}). The masking ratio was selected on the validation partition; no sensitivity analysis over alternative ratios is reported.

\textit{Semi-supervised SML phase:} Starting from the SSL encoder and reconstruction weights, the encoder and all four branches are optimized jointly with \eqref{eq:joint}; class weights $\alpha_c$ are computed from the fold's optimization-training partition only.

Competing models are trained using the configurations described in their corresponding papers or repositories, including their model-specific preprocessing, augmentation, optimization, schedules, and objectives. Each starts from pretrained weights for its architecture. The evaluation partitions and metric definitions are shared; a single training configuration is not imposed on all methods. The nn-UNet~\citep{isensee2021nnunet}, nnWNet~\citep{zhou2025nnwnet}, and YoloSeg~\citep{zhang2026yoloseg} entries follow their authors' configurations, rather than standalone network components trained under the proposed optimizer.

For the ablation, A0 uses the official TransUNet architecture~\citep{transunetcode}, comprising a hybrid CNN--transformer encoder and CNN upsampling decoder. Its explicit exception is the boundary-weighted segmentation loss in \eqref{eq:seg}, also used by A1$^{*}$ and A1--A4. The proposed segmentation pathway additionally contains transformer refinement. The SSMT-Net breast-data adaptation is specified below.

MSS-Trans-Net uses AdamW with learning rate $10^{-4}$, weight decay $10^{-4}$, and a cosine schedule in both phases. The batch size is 24, automatic mixed precision is enabled, and the global gradient norm is clipped at 0.5. These are the proposed framework's settings; competitor settings follow their respective sources.

For the ablation configurations, the maximum total training allowance is 200 epochs. A0 receives up to 200 supervised epochs and converged between 175 and 185 epochs across its five folds. A1--A4 and the reconstruction controls receive 50 SSL epochs followed by at most 150 second-phase epochs, with early-stopping patience 15 and minimum improvement zero. The second phases of A1--A4 converged between 120 and 140 epochs, corresponding to convergence after 170--190 epochs across the two phases. Thus, pretraining reallocates the first 50 epochs of the common maximum allowance; it is not added to a 200-epoch supervised schedule. These epoch allocations do not imply identical measured computation per epoch. Full-target MSS-Trans-Net training uses the same two-phase allocation on BUS-BRA.

For each proposed-framework or ablation run, the checkpoint with the lowest validation loss of the active phase objective (reconstruction loss for SSL, the active second-phase objective thereafter) is retained. SSL validation requires image content only; annotations enter the supervised terms during SML validation. Each fold model's selected checkpoint is used for zero-shot evaluation and initializes its limited-target fine-tuning.

Experiments use Python 3.11.7 and PyTorch 2.10.0 with CUDA 12.8 on a single NVIDIA RTX A6000 GPU.

\subsubsection*{Reconstruction Controls and SSMT-Net Adaptation}
A1$^{*}$ replaces masked reconstruction pretraining with unmasked reconstruction, followed by the same second-phase configuration as A1. Both use the same BUSI folds, proposed segmentation architecture and loss, preprocessing, maximum phase allocations, patience, and validation-based checkpoint rule. A0 retains the official TransUNet decoder, while this matched pair uses the proposed segmentation pathway. The A1$^{*}$/A1 comparison therefore evaluates the reconstruction pretext while holding the subsequent second-phase configuration fixed.

A3$^{**}$ is a local implementation based on the authors' SSMT-Net implementation~\citep{farooq2026ssmt}, evaluated on the same BUSI folds and training images. The gland-segmentation objective is assigned zero weight, without introducing a breast gland target or a classification objective. Its published coefficient of 0.10 is distributed equally among lesion segmentation, relative-size prediction, and reconstruction. Starting from the published coefficients 0.80, 0.10, 0.05, and 0.05, this gives $5/6$ for lesion segmentation and $1/12$ each for relative-size prediction and reconstruction. The remaining published loss definitions are retained, with the relative-size task applied to breast lesion occupancy. In both phases, unmasked reconstruction recovers the complete image from its complete input, rather than restricting recovery to hidden patches. The common epoch allocation and validation rule are used, and no images outside the BUSI optimization-training partition enter source pretraining.

A3$^{**}$ consequently provides a comparison with the adapted predecessor as a complete configured model. Its published loss definitions and redistributed weights differ from the proposed objective, so A3 versus A3$^{**}$ does not isolate masking alone. A1 versus A1$^{*}$ supplies the direct pretext comparison; A4 versus A3 examines the incremental classification term under the proposed training design.

\subsubsection*{Evaluation Metrics and Reporting Conventions}
Segmentation is evaluated per image from the binary predicted and reference masks. Let TP, FP, FN, and TN denote foreground true-positive, false-positive, false-negative, and background true-negative pixel counts. For nonzero denominators, the Dice similarity coefficient (DSC), IoU, precision, and sensitivity are
\begin{equation}
\begin{aligned}
 \mathrm{DSC}&=\frac{2\mathrm{TP}}{2\mathrm{TP}+\mathrm{FP}+\mathrm{FN}},\\
 \mathrm{IoU}&=\frac{\mathrm{TP}}{\mathrm{TP}+\mathrm{FP}+\mathrm{FN}},\\
 \mathrm{Precision}&=\frac{\mathrm{TP}}{\mathrm{TP}+\mathrm{FP}},\\
 \mathrm{Sensitivity}&=\frac{\mathrm{TP}}{\mathrm{TP}+\mathrm{FN}}.
\end{aligned}
 \label{eq:segmetrics}
\end{equation}
Specificity is $\mathrm{TN}/(\mathrm{TN}+\mathrm{FP})$, and pixel accuracy is $(\mathrm{TP}+\mathrm{TN})/(\mathrm{TP}+\mathrm{TN}+\mathrm{FP}+\mathrm{FN})$. The BUSI segmentation tables in \nameref{sec:results} report means and image-level SD over these 647 pooled images. BUS-BRA zero-shot cells are means of the five model-level scores, unlike BUSI's pooled image-level reporting; target-training results use the fixed BUS-BRA test partition.

BUSI classification accuracy is the fraction of correctly classified images among all 780 pooled held-out predictions. Precision, recall, specificity, and F1 for the proposed classifier are unweighted macro averages across normal, benign, and malignant, each class treated as positive against the other two; class precision and recall use the per-class TP, FP, and FN counts, and class specificity is $\mathrm{TN}_c/(\mathrm{TN}_c+\mathrm{FP}_c)$. F1 is calculated per class before averaging:
\begin{equation}
 \mathrm{MacroF1}=\frac{1}{3}\sum_{c=1}^{3}
 \frac{2\mathrm{TP}_c}{2\mathrm{TP}_c+\mathrm{FP}_c+\mathrm{FN}_c}.
 \label{eq:classmetrics}
\end{equation}
For auxiliary BUS-BRA classification (\nameref{sec:results}), we report averages of the five per-model row-normalized binary confusion matrices and ROC curves. Each model's zero-shot ROC uses \eqref{eq:binarymapping}; curves are averaged, not diagnostic probabilities before prediction.

\subsection*{Use of Artificial Intelligence Tools}
The authors used ChatGPT (OpenAI; model: GPT-6 Astra; https://chatgpt.com/) to assist with grammar and language editing. The authors reviewed the edited text and take full responsibility for the final manuscript.

\section*{Results}
\namedlabel{sec:results}{Results}
\nameref{sec:res_busi} compares MSS-Trans-Net with 15 segmentation baselines, an adapted SSMT-Net, and published BUSI segmentation and three-class classification studies, \nameref{sec:res_ablation} reports the component ablation, \nameref{sec:res_transfer} evaluates BUS-BRA segmentation and auxiliary classification under zero-shot and limited-target fine-tuning of BUSI-trained models and under full-target training from pretrained initialization without BUSI weights, and \nameref{sec:res_qual} presents qualitative contour and HiResCAM attribution comparisons.

\subsection*{Comparative Evaluation on BUSI}
\namedlabel{sec:res_busi}{Comparative Evaluation on BUSI}
\subsubsection*{Comparison with Locally Implemented Segmentation Models}

\begin{table}[tbp]
\caption{BUSI segmentation performance on 647 lesion-bearing images pooled across five held-out folds. MSS-Trans-Net and locally implemented comparators use the common evaluation partitions. Values are mean percentages with image-level SD where available; normal images are excluded. Bold marks the best mean in each column.}
\label{tab:busi_local}
\centering
\begingroup\small
\setlength{\tabcolsep}{3pt}\renewcommand{\arraystretch}{1.18}
\begin{adjustbox}{max width=\textwidth}
\begin{tabular}{lrrrrr}
\toprule
Method & DSC & IoU & Precision & Sensitivity & Specificity \\
\midrule
\modelcite{SwinUNet}{cao2023swinunet} & 83.93 $\pm$ 23.26 & 77.22 $\pm$ 25.13 & 85.33 $\pm$ 22.89 & 85.63 $\pm$ 23.53 & 98.26 $\pm$ 4.36 \\
\modelcite{TransUNet}{chen2024transunet} & 83.32 $\pm$ 24.86 & 77.05 $\pm$ 27.49 & 86.79 $\pm$ 21.58 & 84.84 $\pm$ 24.00 & 97.20 $\pm$ 6.58 \\
\modelcite{PraNet}{fan2020pranet} & 83.16 $\pm$ 25.90 & 77.00 $\pm$ 26.88 & 83.41 $\pm$ 26.38 & 84.60 $\pm$ 25.95 & 98.32 $\pm$ 4.60 \\
\modelcite{EMCAD}{rahman2024emcad} & 82.47 $\pm$ 27.47 & 76.50 $\pm$ 28.24 & 83.42 $\pm$ 26.39 & 82.53 $\pm$ 28.66 & \textbf{99.02 $\pm$ 1.21} \\
\modelcite{MambaUNet}{wang2024mamba} & 80.94 $\pm$ 26.48 & 74.12 $\pm$ 28.24 & 84.04 $\pm$ 25.30 & 82.38 $\pm$ 27.74 & 98.21 $\pm$ 5.03 \\
\modelcite{CFCM}{wang2026cfcm} & 80.91 $\pm$ 27.06 & 74.28 $\pm$ 29.06 & 83.62 $\pm$ 27.12 & 82.53 $\pm$ 27.17 & 97.52 $\pm$ 7.25 \\
\modelcite{TransAttUNet}{chen2024transattunet} & 80.15 $\pm$ 26.99 & 73.19 $\pm$ 28.69 & 81.31 $\pm$ 25.85 & 82.80 $\pm$ 28.19 & 97.62 $\pm$ 5.18 \\
\modelcite{nn-UNet}{isensee2021nnunet} & 79.93 $\pm$ 28.69 & 73.47 $\pm$ 30.05 & 80.24 $\pm$ 28.89 & 80.98 $\pm$ 28.67 & 97.93 $\pm$ 4.42 \\
\modelcite{nnWNet}{zhou2025nnwnet} & 78.50 $\pm$ 28.54 & 71.47 $\pm$ 29.81 & 81.24 $\pm$ 27.30 & 80.19 $\pm$ 29.83 & 98.15 $\pm$ 5.12 \\
\modelcite{FusionUNet}{li2024fusionunet} & 77.76 $\pm$ 28.66 & 70.58 $\pm$ 30.39 & 81.30 $\pm$ 27.79 & 79.59 $\pm$ 29.39 & 97.87 $\pm$ 5.73 \\
\modelcite{YoloSeg}{zhang2026yoloseg} & 76.09 $\pm$ 29.75 & 68.59 $\pm$ 30.67 & 80.36 $\pm$ 27.50 & 77.46 $\pm$ 32.22 & 98.60 $\pm$ 2.82 \\
\modelcite{PraNet-V2}{hu2025pranet2} & 75.54 $\pm$ 31.26 & 68.42 $\pm$ 31.41 & 76.13 $\pm$ 30.36 & 79.12 $\pm$ 32.82 & 98.10 $\pm$ 3.69 \\
\modelcite{MK-UNet}{rahman2025mkunet} & 75.20 $\pm$ 31.11 & 68.06 $\pm$ 31.95 & 76.79 $\pm$ 30.03 & 79.26 $\pm$ 31.91 & 97.36 $\pm$ 5.11 \\
\modelcite{MDPNet}{kamara2025mdpnet} & 74.92 $\pm$ 32.54 & 68.18 $\pm$ 33.04 & 79.99 $\pm$ 30.99 & 74.69 $\pm$ 32.55 & 97.52 $\pm$ 7.15 \\
\modelcite{MSDUNet}{li2025msdunet} & 74.79 $\pm$ 33.17 & 68.54 $\pm$ 34.45 & 75.69 $\pm$ 31.67 & 78.84 $\pm$ 33.22 & 96.02 $\pm$ 11.28 \\
\modelcite{SSMT-Net}{farooq2026ssmt} & 84.92 $\pm$ 21.43 & 78.87 $\pm$ 21.32 & 87.74 $\pm$ 23.12  & 85.87 $\pm$ 22.81 & 98.45 $\pm$ 4.62  \\
Proposed & \textbf{86.42 $\pm$ 20.75} & \textbf{80.07 $\pm$ 22.65} & \textbf{88.44 $\pm$ 21.01} & \textbf{86.35 $\pm$ 22.06} & 98.61 $\pm$ 3.87 \\
\bottomrule
\end{tabular}
\end{adjustbox}
\endgroup
\end{table}

Table~\ref{tab:busi_local} compares MSS-Trans-Net with 15 locally implemented segmentation baselines and the breast-data SSMT-Net adaptation. The methods use the common BUSI partitions and evaluation procedure of \nameref{sec:setup}. Competing models follow their authors' paper or repository configurations, with A0's segmentation-loss exception and the breast-data SSMT-Net adaptation specified in \nameref{sec:setup}.

MSS-Trans-Net obtains the highest mean DSC, IoU, precision, and sensitivity in this local comparison. Its 1.50-point DSC and 1.20-point IoU advantages over adapted SSMT-Net~\citep{farooq2026ssmt} show the numerical benefit of the complete masked-reconstruction and diagnostic-learning configuration over its closest predecessor. SwinUNet~\citep{cao2023swinunet} and TransUNet~\citep{chen2024transunet} remain the strongest overlap-based models among the original 15 baselines, followed by PraNet~\citep{fan2020pranet} and EMCAD~\citep{rahman2024emcad}. The hybrid encoder supplies local texture and global context; prediction-guided decoding refines lesion localization, while masked reconstruction and auxiliary tasks adapt these representations to ultrasound appearance and diagnosis. EMCAD retains the highest specificity, whereas the joint precision and sensitivity of MSS-Trans-Net support effective foreground recovery with controlled false-positive predictions.

\FloatBarrier
\subsubsection*{Comparison with Published Breast Ultrasound Segmentation Models}

\begin{table}[tbp]
\caption{Published BUSI segmentation results and the proposed lesion-only result on 647 pooled held-out images. Values are percentages; source partitions, target definitions, and aggregation may differ. Dashes mark metrics not reported by the source study.}
\label{tab:busi_published}
\centering
\begingroup\small
\setlength{\tabcolsep}{3pt}\renewcommand{\arraystretch}{1.18}
\begin{adjustbox}{max width=\textwidth}
\begin{tabular}{lrrrrrr}
\toprule
Method & Year & DSC & IoU & Precision & Sensitivity & Specificity \\
\midrule
\modelcite{BO-Net}{bs1} & 2023 & 79.54 & 70.33 & 82.75 & 82.51 & 98.14 \\
\modelcite{SaTransformer}{bs2} & 2023 & 86.34 & 83.12 & 88.32 & 89.51 & \textemdash{} \\
\modelcite{BiU-Net}{bs3} & 2024 & 85.50 & 76.73 & \textemdash{} & \textemdash{} & \textemdash{} \\
\modelcite{DAU-Net}{bs4} & 2024 & 74.23 & 65.32 & 73.81 & 74.59 & \textemdash{} \\
\modelcite{TNM-UNet}{bs5} & 2025 & 79.18 & 70.16 & \textemdash{} & 85.08 & \textemdash{} \\
\modelcite{Trans-MBS-S}{bs6} & 2026 & 85.94 & 77.71 & 87.46 & 87.42 & 98.35 \\
\modelcite{MLSS-GAN}{bs7} & 2026 & 79.00 & 73.00 & \textemdash{} & \textemdash{} & \textemdash{} \\
Proposed & 2026 & 86.42 & 80.07 & 88.44 & 86.35 & 98.61 \\
\bottomrule
\end{tabular}
\end{adjustbox}
\endgroup
\end{table}

Table~\ref{tab:busi_published} places the proposed framework alongside published BUSI segmentation methods. BO-Net~\citep{bs1} explicitly learns lesion boundaries and enhances contextual features, SaTransformer~\citep{bs2} jointly models segmentation and classification through semantic interaction, and BiU-Net~\citep{bs3} fuses local CNN and global transformer features at single and multiple scales; the hybrid CNN--transformer, segmentation-prioritized multitask design of MSS-Trans-Net shares elements with each. DAU-Net~\citep{bs4} adds positional convolutional and shifted-window attention to a residual U-Net~\citep{ronneberger2015unet}, TNM-UNet~\citep{bs5} integrates transformer attention into a Mamba encoder with adapted skip-feature fusion, and Trans-MBS-S~\citep{bs6} searches multibranch skip connections; these designs primarily strengthen attention or feature fusion. MLSS-GAN~\citep{bs7} exploits labeled and unlabeled data through image- and pixel-level adversarial learning; its listed fully labeled setting aggregates a multiclass pixel-label task rather than the binary lesion foreground evaluated here and is therefore not an identical endpoint. The proposed framework instead learns from label-free masked reconstruction before and during semi-supervised multitask training, without an adversarial discriminator.

Among the listed entries, MSS-Trans-Net has the highest DSC (by 0.08 points over SaTransformer~\citep{bs2}), precision (by 0.12 points), and available specificity (by 0.26 points over Trans-MBS-S~\citep{bs6}), whereas SaTransformer and Trans-MBS-S report higher sensitivity and SaTransformer higher IoU. Margins of this size across heterogeneous partitions and evaluation conventions do not establish a ranking; they indicate only that the framework reaches the range of recent BUSI segmentation studies, and the local comparison in Table~\ref{tab:busi_local} and the ablation in \nameref{sec:res_ablation} provide the stronger basis for attribution.

\subsubsection*{Comparison with Published Three-Class Classification Models}
\begin{table}[tbp]
\caption{Published three-class BUSI classification results (normal, benign, malignant). The proposed row uses all 780 pooled held-out images: accuracy is overall, while precision, recall, specificity, and F1 are unweighted macro averages. Published rows retain source conventions. Dashes mark metrics not reported by the source study.}
\label{tab:busi_class_three}
\centering
\begingroup\small
\setlength{\tabcolsep}{3pt}\renewcommand{\arraystretch}{1.18}
\begin{adjustbox}{max width=\columnwidth}
\begin{tabular}{lrrrrr}
\toprule
Method & Acc. & Prec. & Recall & Spec. & F1 \\
\midrule
\modelcite{Deep ensemble}{bc1} & 97.04 & 97.20 & 96.87 & 98.17 & 96.76 \\
\modelcite{UltraScanNet}{bc2} & 91.67 & 90.72 & 91.74 & \textemdash{} & 90.96 \\
\modelcite{ViT + MLP ensemble}{bc3} & 94.03 & 93.25 & 93.07 & \textemdash{} & 93.00 \\
Proposed & 97.44 & 95.64 & 98.47 & 98.97 & 96.89 \\
\bottomrule
\end{tabular}
\end{adjustbox}
\endgroup
\end{table}

Although classification is auxiliary, Table~\ref{tab:busi_class_three} compares it with published studies on the same BUSI normal--benign--malignant task. The deep ensemble~\citep{bc1} combines transfer-learned MobileNetV2 and DenseNet201 features with feature selection, UltraScanNet~\citep{bc2} uses a hybrid convolutional, attention, and Mamba-inspired state-space backbone, and the ViT + MLP ensemble~\citep{bc3} classifies lesion-focused regions with multilayer perceptrons on features from several transformer models. These studies emphasize dedicated classification representations or ensemble diversity.

The proposed framework achieves 97.44\% overall accuracy and 96.89\% macro F1, within the range of the listed dedicated classifiers (the macro-F1 difference from the deep ensemble~\citep{bc1}, which has higher precision, is 0.13 percentage points) despite the small auxiliary classification coefficient. Spatial supervision, reconstruction, and relative-area learning may help the shared encoder retain lesion-relevant features for the independent deep classification head. Unlike the ensemble and lesion-focused approaches, the classifier uses pooled shared features and requires no reference lesion mask at inference. Data partitions, region selection, and metric averaging differ across the listed studies, so the published values should be interpreted with caution.

\subsection*{Ablation Study}
\namedlabel{sec:res_ablation}{Ablation Study}
\begin{table}[tbp]
\caption{BUSI ablation on 647 lesion-bearing images pooled across five held-out folds. A0 is the supervised TransUNet~\citep{chen2024transunet} baseline in Table~\ref{tab:busi_local}. P: reconstruction pretraining; R: reconstruction retained during SML; A: relative-area regression; C: classification. A4 is the complete framework; starred controls are defined below. Values are mean percentages with image-level SD where available; normal images are excluded. Bold marks the best mean in each column.}
\label{tab:busi_ablation}
\centering\begingroup\small
\setlength{\tabcolsep}{3pt}\renewcommand{\arraystretch}{1.18}
\textbf{(a) Components and overlap metrics}\par\smallskip
\begin{adjustbox}{max width=\linewidth}
\begin{tabular}{lccccrr}
\toprule
Configuration & P & R & A & C & DSC & IoU \\\midrule
A0 & $\times$ & $\times$ & $\times$ & $\times$ & 83.32 $\pm$ 24.86 & 77.05 $\pm$ 27.49 \\
A1$^{*}$ & $\checkmark$ & $\times$ & $\times$ & $\times$ & 83.62 $\pm$ 24.32 & 77.31 $\pm$ 27.17 \\
A1 & $\checkmark$ & $\times$ & $\times$ & $\times$ & 84.07 $\pm$ 24.11 & 77.89 $\pm$ 26.87 \\
A2 & $\checkmark$ & $\checkmark$ & $\times$ & $\times$ & 84.50 $\pm$ 24.70 & 78.68 $\pm$ 26.78 \\
A3 & $\checkmark$ & $\checkmark$ & $\checkmark$ & $\times$ & 85.45 $\pm$ 24.12 & 79.63 $\pm$ 24.66 \\
A3$^{**}$ & $\checkmark$ & $\checkmark$ & $\checkmark$ & $\times$ & 84.92 $\pm$ 21.32 & 78.87 $\pm$ 25.07 \\
A4 & $\checkmark$ & $\checkmark$ & $\checkmark$ & $\checkmark$ & \textbf{86.42 $\pm$ 20.75} & \textbf{80.07 $\pm$ 22.65} \\
\bottomrule\end{tabular}\end{adjustbox}
\par\medskip
\textbf{(b) Additional segmentation metrics}\par\smallskip
\begin{adjustbox}{max width=\linewidth}
\begin{tabular}{lrrrr}
\toprule
Configuration & Pixel acc. & Precision & Sensitivity & Specificity \\\midrule
A0 & 95.52 $\pm$ 7.60 & 86.79 $\pm$ 21.58 & 84.84 $\pm$ 24.00 & 97.20 $\pm$ 6.58 \\
A1$^{*}$ & 95.85 $\pm$ 6.92 & 86.93 $\pm$ 23.32 & 85.11 $\pm$ 23.82 & 97.78 $\pm$ 6.18 \\
A1 & 96.17 $\pm$ 4.91 & 87.40 $\pm$ 23.60 & 85.76 $\pm$ 24.05 & 98.24 $\pm$ 3.79 \\
A2 & 96.52 $\pm$ 6.65 & 87.67 $\pm$ 24.53 & 85.82 $\pm$ 23.41 & 98.35 $\pm$ 5.99 \\
A3 & 97.27 $\pm$ 5.86 & 87.94 $\pm$ 24.88 & 86.04 $\pm$ 24.15 & 98.53 $\pm$ 2.38 \\
A3$^{**}$ & 96.81 $\pm$ 6.35 & 87.74 $\pm$ 23.75 & 85.87 $\pm$ 23.16 & 98.45 $\pm$ 4.65 \\
A4 & \textbf{97.81 $\pm$ 4.73} & \textbf{88.44 $\pm$ 21.01} & \textbf{86.35 $\pm$ 22.06} & \textbf{98.61 $\pm$ 3.87} \\
\bottomrule\end{tabular}\end{adjustbox}
\par\vspace{3pt}
\begin{minipage}{\textwidth}\footnotesize
$^{*}$ A1 with unmasked reconstruction during SSL, followed by the same second-phase configuration as A1.\par
$^{**}$ BUSI-adapted SSMT-Net~\citep{farooq2026ssmt}: gland loss is zero, and its coefficient is distributed equally among the remaining tasks.
\end{minipage}

\endgroup\end{table}

Table~\ref{tab:busi_ablation} evaluates all configurations on the same 647 pooled lesion-bearing BUSI test images. A0 is the official TransUNet~\citep{transunetcode} segmentation baseline, trained with the same segmentation loss \eqref{eq:seg} used by A1--A4. The A0-to-A1 comparison includes the proposed segmentation pathway and masked-reconstruction pretraining; the matched A1$^{*}$/A1 pair isolates the pretext choice. Within the proposed architecture, the sequence includes masked-reconstruction pretraining (A1), reconstruction retained during SML (A2), relative-area regression (A3), and diagnostic classification (A4). Mean DSC increases from 83.32\% to 84.07\%, 84.50\%, 85.45\%, and 86.42\%, with a cumulative 3.10-percentage-point gain; IoU increases at every step. The phase allocation and fold convergence ranges are reported in \nameref{sec:protocol}, within the same maximum total epoch allowance.

The unmasked control A1$^{*}$ achieves 83.62\% DSC and 77.31\% IoU, compared with 84.07\% and 77.89\% for masked A1. The 0.45-point DSC and 0.58-point IoU advantages favor learning to recover missing image content over reconstruction from a complete input under the matched second-phase configuration. Both forms of source pretraining improve mean overlap over A0, but masked reconstruction produces the larger gain. This is consistent with requiring representations to encode contextual appearance rather than relying only on visible local intensities.

Continued reconstruction in A2 raises DSC by 0.43 points and IoU by 0.79 points over A1, retaining an image-derived appearance signal while segmentation learns boundaries~\citep{he2022mae,zhou2021genesis}. Relative-area supervision in A3 adds a global occupancy constraint to shared features, yielding a further 0.95-point DSC and 0.95-point IoU increase. Classification in A4 adds diagnostic semantics and raises DSC by 0.97 points and IoU by 0.44 points over A3, despite receiving only a small auxiliary coefficient. The updated precision, sensitivity, pixel accuracy, and specificity means also increase through A0--A4, supporting the complementary roles of appearance, extent, and diagnostic supervision.

A3$^{**}$, the adapted SSMT-Net~\citep{farooq2026ssmt}, achieves 84.92\% DSC and 78.87\% IoU. A3 has higher means by 0.53 and 0.76 points, respectively, while A4 exceeds the predecessor by 1.50 DSC and 1.20 IoU points. The DSC margin can be described as the 0.53-point difference between the reconstruction-plus-area configurations, followed by the 0.97-point classification increment. The first comparison also changes published loss definitions and weighting, so it evaluates the broader training configuration; the A1$^{*}$/A1 comparison provides the cleaner test of the reconstruction pretext. These are descriptive mean differences, without a claim of statistical significance. The sequential study measures conditional contributions within the evaluated configurations rather than every possible component interaction.

\subsection*{Robustness and Cross-Data Analysis}
\namedlabel{sec:res_transfer}{Robustness and Cross-Data Analysis}
\begin{table}[tbp]
\caption{BUS-BRA segmentation on the fixed patient-disjoint test partition. (a) Zero-shot: means across five BUSI fold models. (b) Limited-target: each source model adapted separately, with the proposed encoder frozen. (c) Full-target: complete proposed SSL--SML training from ImageNet, without BUSI weights; all encoders trainable during full-target training. Partitions follow \nameref{sec:setup}. Values are mean percentages; SDs omitted for space. Bold marks the best available mean.}
\label{tab:transfer_segmentation}
\centering
\begingroup\small
\setlength{\tabcolsep}{4pt}\renewcommand{\arraystretch}{1.16}
\begin{adjustbox}{max width=\textwidth}
\begin{tabular}{l*{9}{r}}
\toprule
 & \multicolumn{3}{c}{(a) Zero-shot} & \multicolumn{3}{c}{(b) Limited-target fine-tuning} & \multicolumn{3}{c}{(c) Full-target training} \\
\cmidrule(lr){2-4}\cmidrule(lr){5-7}\cmidrule(lr){8-10}
Method & DSC & IoU & Precision & DSC & IoU & Precision & DSC & IoU & Precision \\
\midrule
\modelcite{TransUNet}{chen2024transunet} & 71.59 & 61.70 & 68.83 & 88.38 & 80.92 & 87.12 & 91.05 & 84.29 & 90.93 \\
\modelcite{SwinUNet}{cao2023swinunet} & 61.33 & 52.76 & 63.60 & \textbf{88.91} & 81.10 & 88.72 & 90.73 & 83.57 & 90.28 \\
\modelcite{PraNet}{fan2020pranet} & 48.53 & 42.13 & 44.80 & 88.31 & 80.82 & 87.15 & 91.50 & 84.76 & 91.44 \\
\modelcite{EMCAD}{rahman2024emcad} & 70.81 & 60.54 & 65.56 & 87.69 & 79.67 & 86.78 & 90.19 & 82.88 & 89.22 \\
\modelcite{MambaUNet}{wang2024mamba} & 45.06 & 38.69 & 48.40 & 87.07 & 79.10 & 87.28 & 90.34 & 83.43 & 89.75 \\
\modelcite{CFCM}{wang2026cfcm} & 48.74 & 40.07 & 53.81 & 85.52 & 77.01 & \textbf{88.90} & 90.77 & 83.80 & 90.28 \\
\modelcite{TransAttUNet}{chen2024transattunet} & 49.05 & 39.29 & 55.74 & 86.78 & 79.12 & 85.77 & 90.42 & 83.90 & 89.98 \\
\modelcite{nn-UNet}{isensee2021nnunet} & 57.22 & 48.20 & 56.37 & 87.19 & 79.55 & 86.69 & 90.22 & 83.31 & 88.38 \\
\modelcite{nnWNet}{zhou2025nnwnet} & 63.12 & 52.02 & 67.87 & 85.28 & 76.52 & 87.12 & 90.53 & 84.10 & 89.42 \\
\modelcite{FusionUNet}{li2024fusionunet} & 41.03 & 31.46 & 44.36 & 87.77 & 79.09 & 88.73 & 89.53 & 82.52 & 89.47 \\
\modelcite{YoloSeg}{zhang2026yoloseg} & 41.31 & 33.26 & 55.13 & 86.14 & 78.37 & 86.79 & 88.85 & 81.67 & 88.07 \\
\modelcite{PraNet-V2}{hu2025pranet2} & 45.31 & 36.69 & 50.72 & 84.92 & 77.12 & 84.19 & 86.71 & 79.49 & 89.45 \\
\modelcite{MK-UNet}{rahman2025mkunet} & 54.42 & 43.14 & 58.22 & 84.91 & 75.82 & 84.90 & 90.40 & 83.17 & 89.46 \\
\modelcite{MDPNet}{kamara2025mdpnet} & 49.94 & 40.90 & 58.28 & 86.57 & 78.14 & 85.51 & 88.19 & 80.24 & 87.82 \\
\modelcite{MSDUNet}{li2025msdunet} & 50.81 & 42.65 & 53.46 & 81.18 & 71.85 & 81.93 & 86.03 & 77.88 & 84.96 \\
Proposed & \textbf{78.00} & \textbf{68.50} & \textbf{72.77} & 88.78 & \textbf{81.50} & 88.00 & \textbf{92.59} & \textbf{85.98} & \textbf{93.81} \\
\bottomrule
\end{tabular}
\end{adjustbox}
\endgroup
\end{table}

\begin{figure}[tbp]
\centering\includegraphics[width=0.93\textwidth]{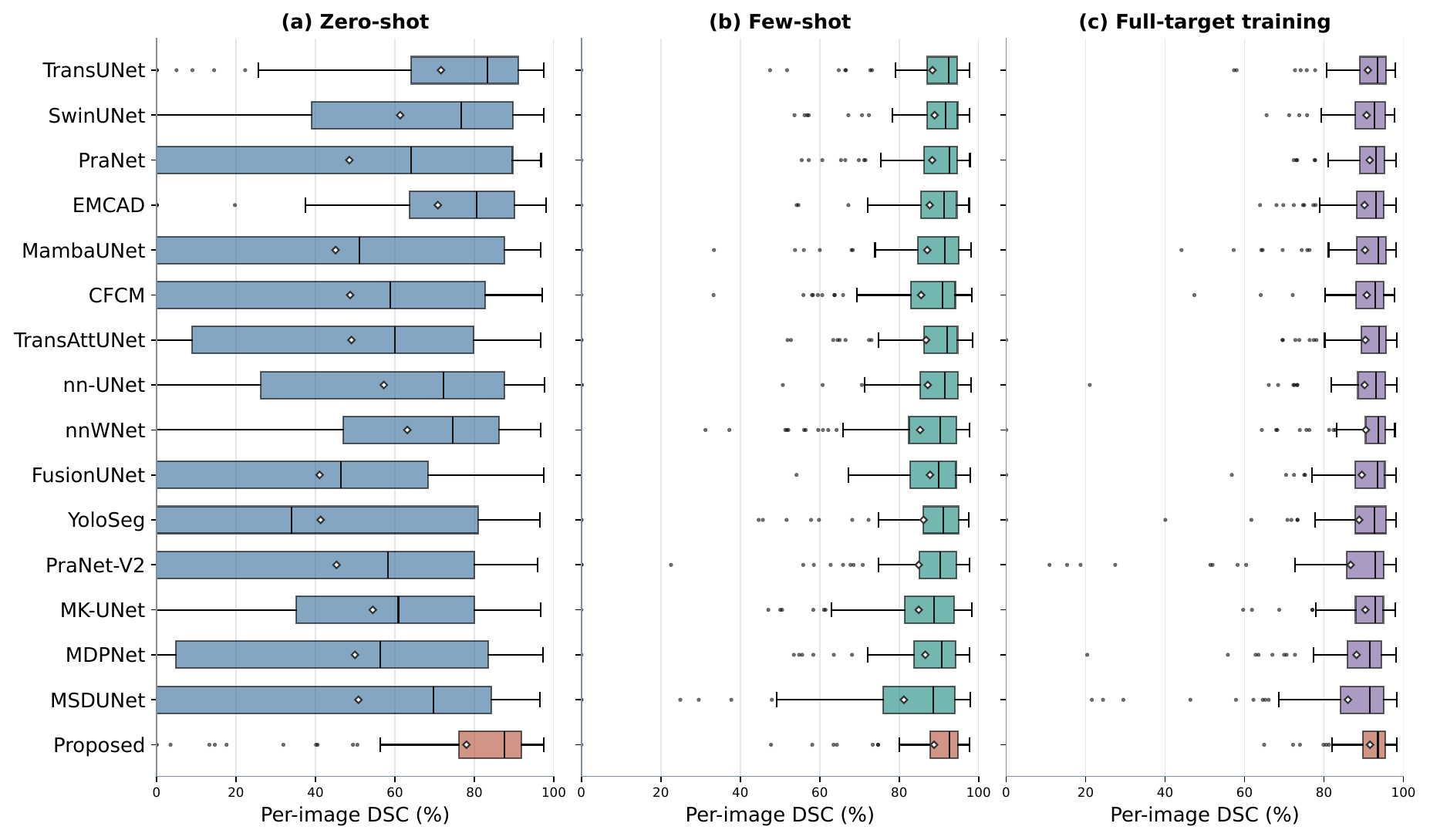}
\caption{BUS-BRA per-image DSC distributions using five evaluated models per method for (a) zero-shot, (b) limited-target fine-tuning (labeled few-shot in the panel), and (c) full-target training. Zero-shot uses the five BUSI fold models, and limited-target fine-tuning adapts each separately. The full-target proposed models use the complete SSL--SML procedure. All methods use the same fixed target test images. Table~\ref{tab:transfer_segmentation}(a) reports the corresponding across-model zero-shot means.}
\label{fig:graph_transfer_distributions}
\end{figure}

\begin{figure}[tbp]
\centering\includegraphics[width=\textwidth]{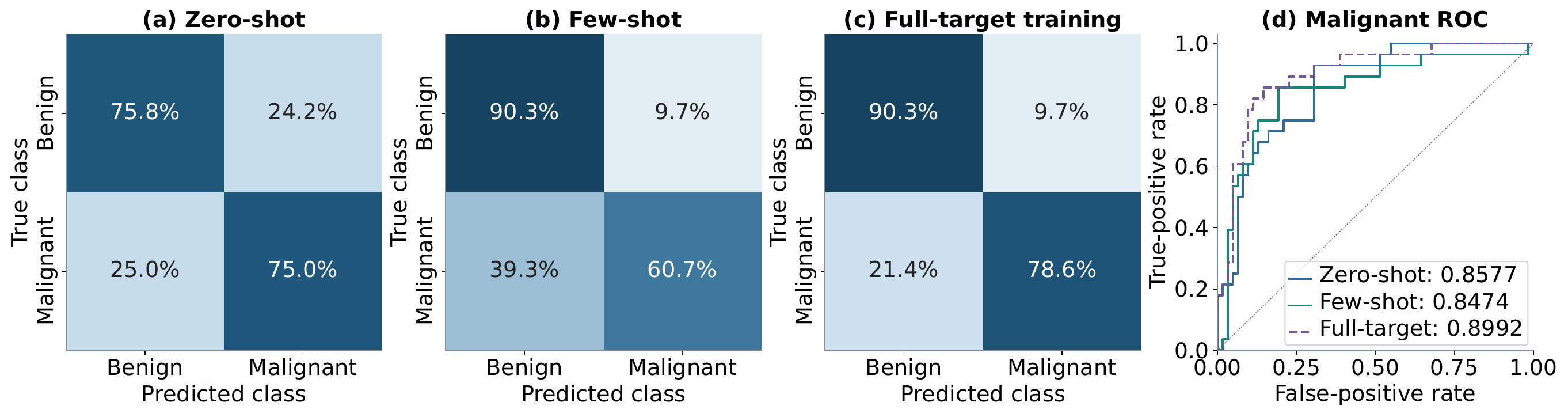}
\caption{Auxiliary BUS-BRA benign--malignant classification by MSS-Trans-Net using five evaluated models per setting on the fixed target test set. Mean row-normalized percentage confusion matrices show (a) zero-shot, (b) limited-target fine-tuning (labeled few-shot in the panel), and (c) full-target predictions; (d) shows the mean malignant ROC curves and the displayed area under the curve (AUC) values. Full-target predictions follow complete SSL--SML training. Zero-shot decisions take the larger benign or malignant probability, and ROC scores use \eqref{eq:binarymapping}.}
\label{fig:graph_transfer_proposed_classification}
\end{figure}

\subsubsection*{Segmentation}
On the fixed patient-disjoint BUS-BRA test partition, under the protocols of \nameref{sec:setup}, MSS-Trans-Net has the highest zero-shot DSC, IoU, and precision in Table~\ref{tab:transfer_segmentation}, with a 6.41-percentage-point DSC advantage over the strongest zero-shot comparator, TransUNet~\citep{chen2024transunet}. Label-free reconstruction of BUSI appearance, local--global feature learning, and the complementary supervised objectives are plausible contributors, although the comparison does not isolate their individual effects.

Target adaptation improves segmentation for all models with reported results. In the limited-target setting, MSS-Trans-Net has the highest IoU and remains close to the highest DSC, obtained by SwinUNet~\citep{cao2023swinunet}; CFCM~\citep{wang2026cfcm} has the highest precision. With complete full-target training, MSS-Trans-Net reaches 92.59\% DSC, 85.98\% IoU, and 93.81\% precision, the highest available means in all three columns. Relative to the strongest full-target comparator, PraNet~\citep{fan2020pranet}, the respective margins are 1.09, 1.22, and 2.37 percentage points. The improved overlap and precision support the usefulness of first learning target-domain appearance through masked reconstruction and then coordinating lesion delineation with auxiliary supervision, even when the larger target training pool is available.

Full-target training evaluates the complete proposed SSL--SML procedure, independently initialized from ImageNet. The limited-target and full-target settings still change data quantity, initialization, and encoder trainability together; their difference therefore measures the configured learning regimes rather than an isolated factor. The BUSI reconstruction control supplies the direct masked-versus-unmasked evidence. BUS-BRA results for the adapted SSMT-Net are unavailable and are not included in these transfer rankings.

In the per-image DSC distributions of Fig.~\ref{fig:graph_transfer_distributions}, the proposed model has a higher central zero-shot distribution than the comparators, supporting its stronger typical overlap. After adaptation and full-target training, many models exhibit higher and more concentrated central scores. Low-overlap outliers remain, including for the proposed framework, so favorable average transfer does not imply uniformly reliable predictions.

\FloatBarrier
\subsubsection*{Auxiliary Classification}
Figure~\ref{fig:graph_transfer_proposed_classification} summarizes auxiliary benign--malignant classification under each setting. Limited-target fine-tuning increases the proportion of correctly classified benign images, but malignant recall falls from 75.0\% in zero-shot evaluation to 60.7\% and the malignant ROC AUC decreases slightly. Full-target training also yields high benign recognition, the highest malignant recall of the three settings (78.6\%), and the strongest ROC discrimination. Improved target-domain segmentation therefore does not guarantee parallel improvement in auxiliary classification, which needs separate class-sensitive assessment.

\FloatBarrier
\subsubsection*{Comparison with Published BUS-BRA Studies}
\begin{table}[tbp]
\caption{Published BUS-BRA segmentation results (\%). The proposed row uses complete SSL--SML full-target training on the fixed test partition of Table~\ref{tab:transfer_segmentation}(c). Source protocols may differ; dashes mark unreported metrics.}
\label{tab:busbra_published}
\centering
\begingroup\small
\setlength{\tabcolsep}{2pt}\renewcommand{\arraystretch}{1.12}
\begin{adjustbox}{max width=\columnwidth}
\begin{tabular}{@{}>{\raggedright\arraybackslash}p{2.1in}rrrr@{}}
\toprule
Method & DSC & IoU & Prec. & Sens. \\
\midrule
\modelcite{CMT-BUSNet}{br1} & 90.37 & 83.48 & 89.96 & 92.43 \\
\modelcite{SAM-VMamba}{br2} & 90.25 & 82.54 & 96.19 & 85.43 \\
\modelcite{Swin-DeepLabV3 (BCE-Dice)}{br3} & 88.49 & 79.36 & \textemdash{} & \textemdash{} \\
\modelcite{DDTransUNet}{br4} & 88.23 & 80.75 & \textemdash{} & \textemdash{} \\
\modelcite{D-DDPM}{br5} & 87.30 & 79.78 & 91.71 & 85.65 \\
\modelcite{TCB-Net}{br6} & 80.58 & 71.73 & 80.20 & 86.55 \\
Proposed & 92.59 & 85.98 & 93.81 & 93.37 \\
\bottomrule
\end{tabular}
\end{adjustbox}
\endgroup
\end{table}
Table~\ref{tab:busbra_published} places the full-target result of Table~\ref{tab:transfer_segmentation}(c) in published BUS-BRA context. MSS-Trans-Net has the highest listed DSC, IoU, and sensitivity, with DSC and IoU margins of 2.22 and 2.50 percentage points over CMT-BUSNet~\citep{br1}. SAM-VMamba~\citep{br2} retains higher precision, while the proposed framework combines strong overlap with 93.37\% sensitivity. The results support competitive lesion localization using the complete reconstruction-pretrained multitask framework; heterogeneous partitions and metric conventions remain relevant to cross-study interpretation.

\FloatBarrier
\begin{figure}[tbp]
\centering\includegraphics[width=\textwidth]{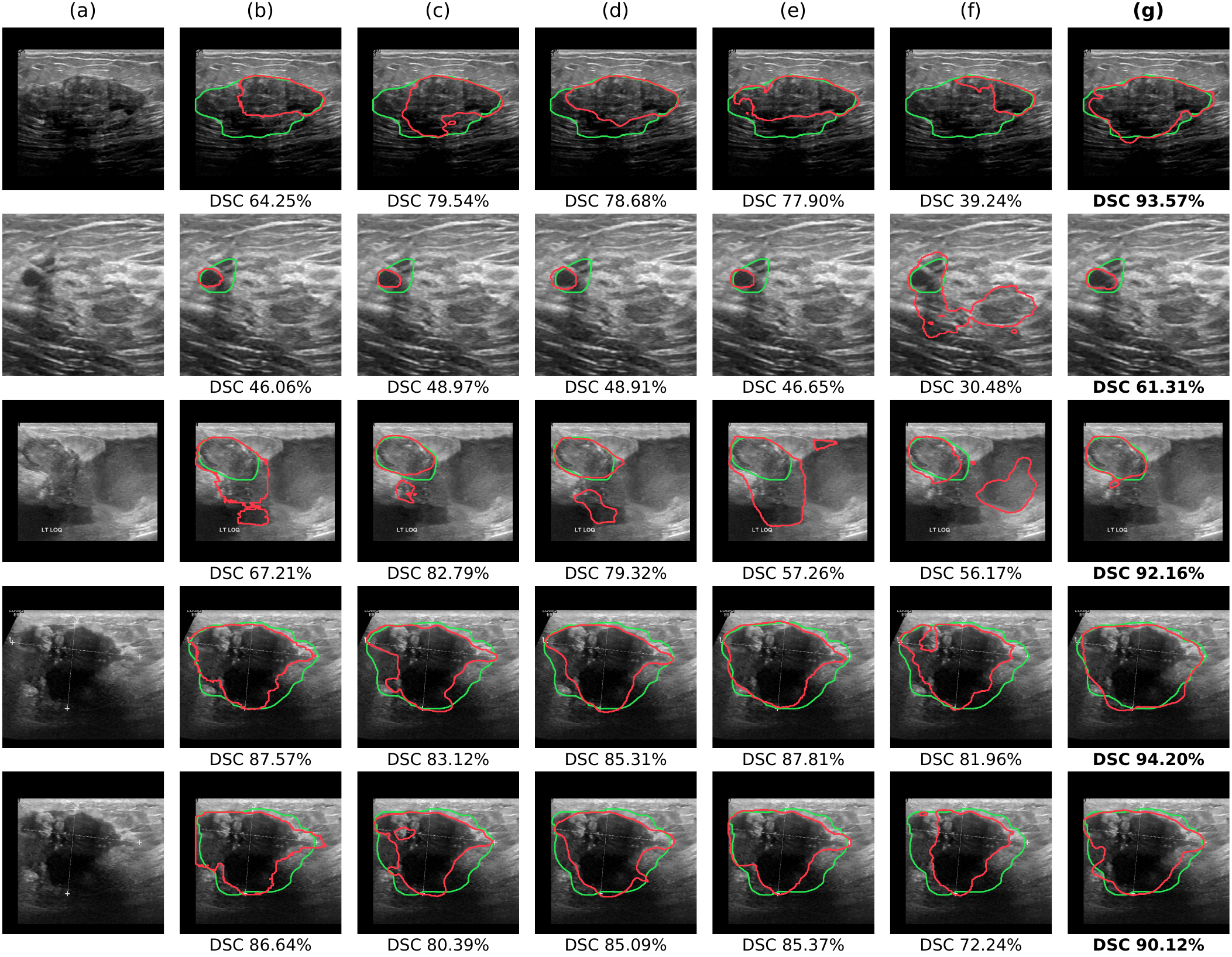}
\caption{Qualitative BUSI segmentation comparison with five baseline models selected from the original 15-method comparison in Table~\ref{tab:busi_local}. (a) Input; (b) SwinUNet~\citep{cao2023swinunet}; (c) TransUNet~\citep{chen2024transunet}; (d) PraNet~\citep{fan2020pranet}; (e) MambaUNet~\citep{wang2024mamba}; (f) EMCAD~\citep{rahman2024emcad}; (g) MSS-Trans-Net. Green and red contours show reference and predicted masks, respectively. Displayed DSC values correspond to the full images. Images are modified from the third-party BUSI dataset~\citep{aldhabyani2020busi}; the source link, terms, and individual files reproduced are listed in \nameref{sec:imagesources}.}
\label{fig:qual-BUSI}
\end{figure}

\begin{figure}[tbp]
\centering\includegraphics[width=\textwidth]{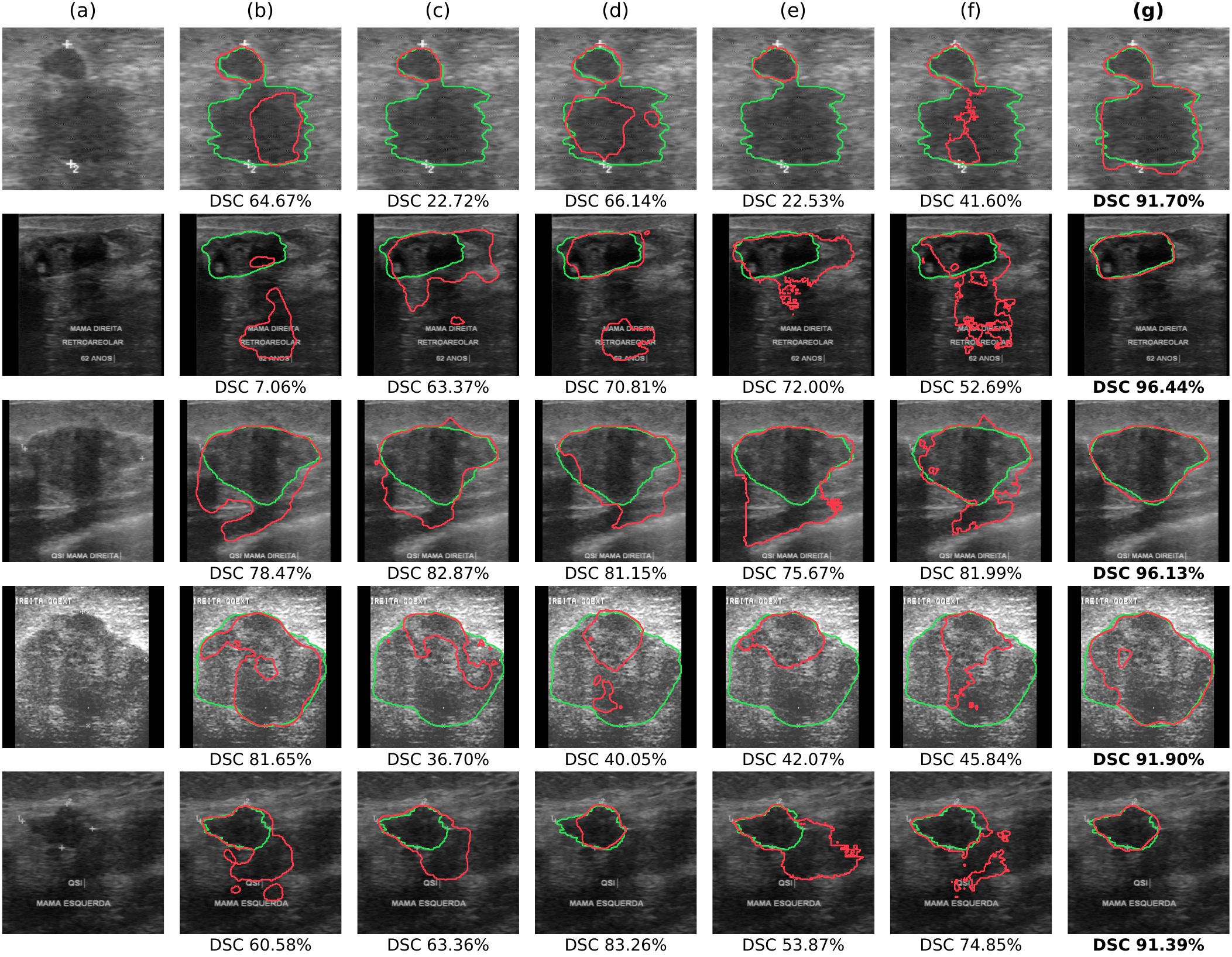}
\caption{Qualitative zero-shot BUS-BRA comparison with the five strongest baseline models by mean zero-shot DSC in Table~\ref{tab:transfer_segmentation}. (a) Input; (b) TransUNet~\citep{chen2024transunet}; (c) EMCAD~\citep{rahman2024emcad}; (d) nnWNet~\citep{zhou2025nnwnet}; (e) SwinUNet~\citep{cao2023swinunet}; (f) nn-UNet~\citep{isensee2021nnunet}; (g) MSS-Trans-Net. Green and red contours show reference and predicted masks, respectively. All predictions use BUSI-only checkpoints without BUS-BRA adaptation. Displayed DSC values correspond to the full images. Images are modified from the third-party BUS-BRA dataset~\citep{busbrarecord}, \copyright{}~PEB/COPPE-UFRJ, licensed under CC BY 4.0 (\url{https://creativecommons.org/licenses/by/4.0/}); the individual files reproduced are listed in \nameref{sec:imagesources}.}
\label{fig:qual-BUS-BRA}
\end{figure}

\begin{figure}[tbp]
\centering\includegraphics[width=\textwidth]{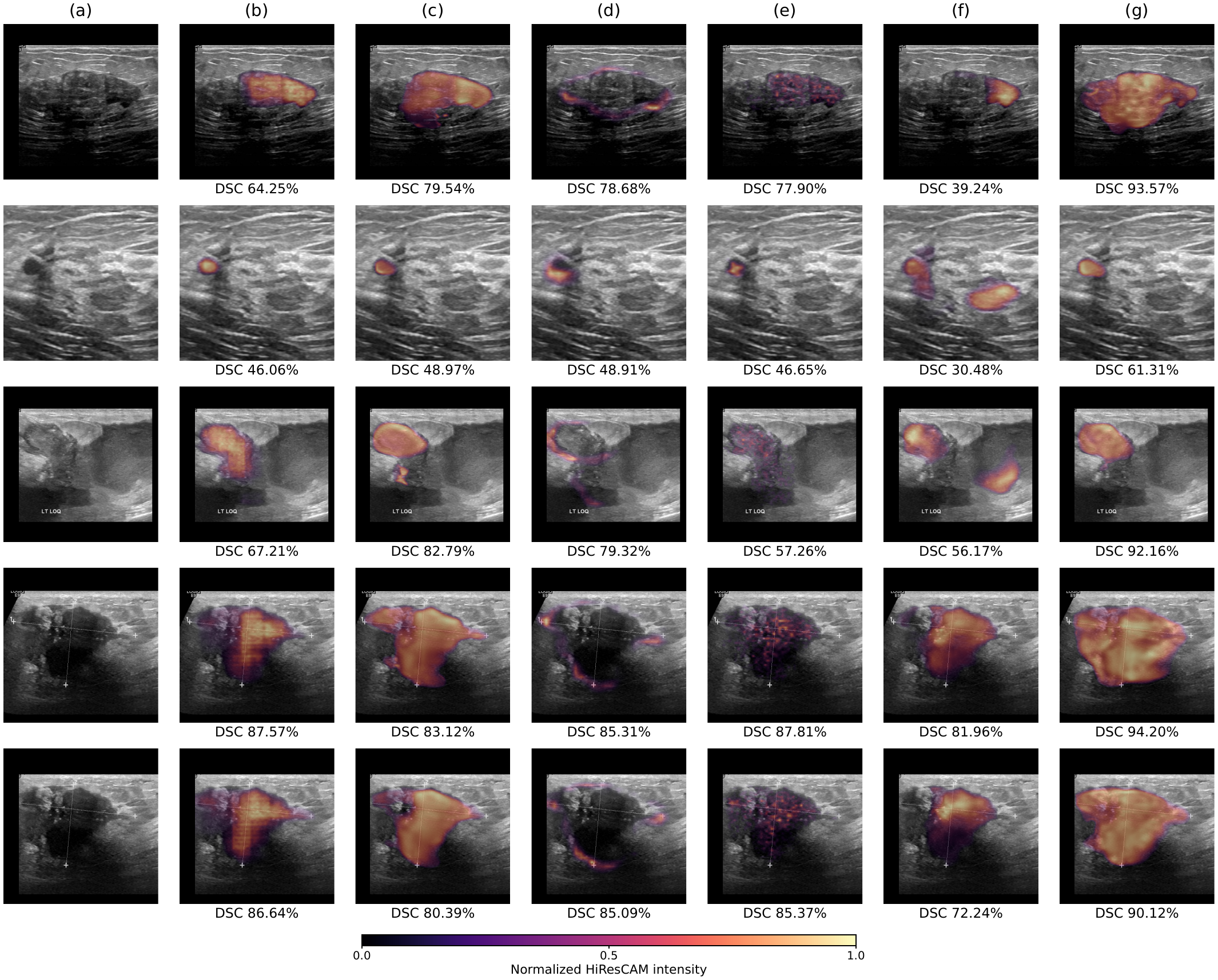}
\caption{HiResCAM~\citep{draelos2021hirescam} segmentation attribution for the same five BUSI images, checkpoints, row order, and display crops as Fig.~\ref{fig:qual-BUSI}. (a) Input; (b) SwinUNet~\citep{cao2023swinunet}; (c) TransUNet~\citep{chen2024transunet}; (d) PraNet~\citep{fan2020pranet}; (e) MambaUNet~\citep{wang2024mamba}; (f) EMCAD~\citep{rahman2024emcad}; (g) MSS-Trans-Net. Each column shows the model's own map and full-image DSC. Attribution uses one fixed late segmentation-decoder feature layer per architecture and the mean foreground logit over that model's fixed predicted-positive region; ground truth is excluded. Maps are independently normalized to $[0,1]$ before cropping; warmer colors indicate larger relative attribution within a map and are not comparable across models or interpretable as probabilities. Images are modified from the third-party BUSI dataset~\citep{aldhabyani2020busi}; the source link, terms, and individual files reproduced are listed in \nameref{sec:imagesources}.}
\label{fig:busi-attention}
\end{figure}

\Needspace{5\baselineskip}
\subsection*{Qualitative and Attribution Analysis}
\namedlabel{sec:res_qual}{Qualitative and Attribution Analysis}

Figures~\ref{fig:qual-BUSI} and~\ref{fig:qual-BUS-BRA} compare the proposed segmentation with five baselines selected from the original segmentation-model evaluation. The added SSMT-Net comparison is quantitative; its predictions are not included in these existing panels.

In Fig.~\ref{fig:qual-BUSI}, several baseline predictions omit lesion regions or extend into adjacent tissue, whereas the proposed contours more closely follow the reference lesion extent, generally with fuller foreground coverage and fewer disconnected false-positive regions; the larger lesions in the final rows show closer boundary agreement. The small lesion in the second row remains difficult: the proposed prediction has the highest displayed DSC, but appreciable contour disagreement persists.

Figure~\ref{fig:qual-BUS-BRA} repeats the comparison under zero-shot transfer. The proposed framework delineates the two separate lesions in the first example and limits the surrounding tissue included by several comparators. Across the remaining examples, its contours better preserve the reference shape and extent, while some baselines miss lesion portions or produce extraneous regions, consistent with the stronger zero-shot overlap in Table~\ref{tab:transfer_segmentation}.

Figure~\ref{fig:busi-attention} shows HiResCAM~\citep{draelos2021hirescam} segmentation attribution for the same BUSI cases. The proposed maps generally distribute positive attribution across the lesion, whereas several comparator maps cover only part of it or include background regions; localized attribution in the difficult small-lesion example still accompanies imperfect delineation. These gradient-based decoder maps are distinct from transformer attention weights or classification explanations and are normalized independently per model, so spatial patterns rather than heat intensity are comparable across columns.

The displayed cases illustrate selected appearances and contour responses. Tables~\ref{tab:busi_local} and~\ref{tab:transfer_segmentation} and Fig.~\ref{fig:graph_transfer_distributions} provide the broader population-level assessment.
\section*{Discussion}
\namedlabel{sec:discussion}{Discussion}
\subsection*{Principal Findings}
The BUSI comparison and expanded ablation support coordinated appearance and task learning within MSS-Trans-Net. Masked reconstruction begins this learning without diagnostic or segmentation labels, using normal as well as lesion-bearing source training images. The direct A1$^{*}$/A1 comparison favors masked over unmasked reconstruction under the same second-phase configuration and phase allowance. Continued reconstruction, relative-area supervision, and classification then produce successive increases in overlap, linking image appearance, lesion occupancy, and diagnostic semantics to a shared representation. The relative-area task contributes an auxiliary occupancy signal; the independent scalar output has not been validated as a clinical measurement.

The 1.50-point DSC advantage over adapted SSMT-Net~\citep{farooq2026ssmt} is measured on the same source folds, with gland supervision disabled and its coefficient redistributed. The A3/A3$^{**}$ comparison evaluates the respective reconstruction-plus-area configurations, including their loss definitions and weights, while A4/A3 identifies the conditional contribution of diagnostic supervision. Together with the unmasked pretraining control, these findings give direct experimental support for the breast-specific training design. Unlike separate large-scale ultrasound pretraining approaches~\citep{jiao2024usfm,yu2025busm2ae}, the source SSL phase uses only the current BUSI optimization-training fold. The HiResCAM patterns in Fig.~\ref{fig:busi-attention} further illustrate lesion-focused responses across the selected examples.

\subsection*{Transfer Behavior and Task Interaction}
The 6.41-point zero-shot DSC margin over TransUNet supports transfer of the BUSI-trained representation without target optimization. Limited-target adaptation freezes that representation and trains the proposed branches, whereas complete full-target training learns target appearance through SSL and then jointly optimizes the encoder and all four branches during SML. The resulting 92.59\% DSC, 85.98\% IoU, and 93.81\% precision show that the proposed procedure remains effective when the target training pool is fully available, with higher available means than the local full-target comparators. These experiments address complementary questions: transfer without target labels, adaptation from a small labeled target pool, and independent learning on the full target pool. The fixed patient-disjoint test set permits comparison across those regimes without target test exposure during optimization.

Auxiliary classification responds differently to adaptation: malignant recall decreases after limited-target fine-tuning even as segmentation improves. The full-target classification results in Fig.~\ref{fig:graph_transfer_proposed_classification} recover malignant recall and improve ROC discrimination. Segmentation and diagnosis therefore require separate assessment, with task weighting and target data availability considered together.

\subsection*{Limitations and Future Work}
BUSI patient-disjointness could not be verified because identifiers were unavailable, whereas BUS-BRA testing is patient-disjoint. In both datasets, validation and test images are excluded from optimization, and held-out test results do not guide development or checkpoint selection. BUSI validation partitions are small, and the reported image-level SDs and fold-model transfer means do not establish uncertainty across repeated training seeds or significance of paired differences. The reconstruction controls and staged ablation examine the evaluated training configurations; masking-only augmentation and all leave-one-out task combinations are not evaluated. Matching the maximum epoch allowance also does not establish identical computational cost. Local comparisons share evaluation partitions while using each authors' training configurations; published comparisons additionally differ in evaluation protocols. Future work should quantify inference and training costs, assess the independent area output, examine paired and seed-level uncertainty, and validate the framework prospectively.

\FloatBarrier
\section*{Conclusions}
\namedlabel{sec:conclusion}{Conclusions}

Breast cancer is a common disease for which early diagnosis is crucial. Existing annotation-driven approaches lack an explicit objective for learning image appearance independently of diagnostic labels or lesion masks. This study therefore proposed MSS-Trans-Net, which uses self-supervised learning (SSL) through masked reconstruction to learn representations of breast ultrasound scans. The initial SSL phase trains the encoder--reconstruction pathway without annotations. The subsequent semi-supervised multitask learning (SML) phase combines one self-supervised task, reconstruction, with three supervised tasks: lesion segmentation, diagnostic classification, and auxiliary relative-area regression. Shared convolutional neural network (CNN)--transformer features connect these complementary objectives, with the largest loss coefficient assigned to segmentation. On five-fold Breast Ultrasound Images (BUSI) evaluation, the framework achieves 86.42\% Dice similarity coefficient (DSC) and 97.44\% three-class accuracy. Its 78.00\% zero-shot DSC on BUS-BRA and 92.59\% DSC after independent complete target training further support cross-data applicability. These findings support coordinated appearance and task learning for breast lesion delineation and diagnostic assistance, with prospective clinical evaluation as the next step.

\section*{Acknowledgements}
We acknowledge the use of the publicly available third-party BUSI~\citep{aldhabyani2020busi} and BUS-BRA~\citep{gomez2024busbra,busbrarecord} datasets. The authors used ChatGPT (OpenAI; model: GPT-6 Astra; \url{https://chatgpt.com}) to assist with grammar and language editing. The authors reviewed the edited text and take full responsibility for the final manuscript.

\section*{Additional Information and Declarations}
\subsection*{Data Availability}
This study uses two public third-party datasets; no new images were collected.
\begin{itemize}
\item BUSI (Breast Ultrasound Images dataset)~\citep{aldhabyani2020busi}: distributed by the dataset authors at \url{https://scholar.cu.edu.eg/?q=afahmy/pages/dataset} (archive \url{https://scholar.cu.edu.eg/Dataset_BUSI.zip}); data article DOI \href{https://doi.org/10.1016/j.dib.2019.104863}{10.1016/j.dib.2019.104863}.
\item BUS-BRA~\citep{gomez2024busbra}: Zenodo record, version 1.0~\citep{busbrarecord}, DOI \href{https://doi.org/10.5281/zenodo.8231412}{10.5281/zenodo.8231412} (\url{https://zenodo.org/records/8231412}), licensed under CC BY 4.0 (\url{https://creativecommons.org/licenses/by/4.0/}).
\end{itemize}

\subsection*{Code Availability}
The source code is available at https://github.com/kanwaal/MSS-TransNet. Version 1.0.0 is archived at Zenodo, DOI 10.5281/zenodo.23902734, and released under the Apache License 2.0.

\subsection*{Third-Party Images}
\namedlabel{sec:imagesources}{Third-Party Images}
Figures~\ref{fig:challenges}, \ref{fig:architecture}, \ref{fig:qual-BUSI}, \ref{fig:qual-BUS-BRA}, and~\ref{fig:busi-attention} reproduce ultrasound images and reference masks from the third-party BUSI and BUS-BRA datasets. The images were modified by cropping, resizing, and black padding, and by adding contours, arrows, masking patterns, reconstructions, attribution maps, or DSC labels.

\textit{BUS-BRA.} The images are \copyright{}~PEB/COPPE-UFRJ and are reused under the CC BY 4.0 license that the rights holder applied to the Zenodo record (license terms: \url{https://creativecommons.org/licenses/by/4.0/}; repository: \url{https://doi.org/10.5281/zenodo.8231412}). The \nolinkurl{LICENSE.txt} file distributed in the archive also grants permission to use, copy, modify, publish, and distribute the dataset, on condition that the dataset article~\citep{gomez2024busbra} is cited and the copyright notice is retained. The reproduced files come from the \nolinkurl{Images} and \nolinkurl{Masks} folders of \url{https://zenodo.org/records/8231412/files/BUSBRA.zip}.

\textit{BUSI.} The images are reused from the dataset authors' public release (\url{https://scholar.cu.edu.eg/?q=afahmy/pages/dataset}), which asks users to cite the data article~\citep{aldhabyani2020busi}. The authors published that article open access under CC BY 4.0 (license terms: \url{https://creativecommons.org/licenses/by/4.0/}), and its supplementary material documents the Baheya Hospital Research Ethics Committee's agreement to publish the dataset publicly (approval no.~Cairo~5.02.2018). The reproduced files come from the class folders of \url{https://scholar.cu.edu.eg/Dataset_BUSI.zip}.

\textit{Individual files reproduced.} Paths are relative to the \texttt{Dataset\_BUSI\_with\_GT} folder of the BUSI archive and the \texttt{BUSBRA} folder of the BUS-BRA archive; contours and masks shown in the figures are derived from the listed reference mask files.
Fig.~\ref{fig:challenges}: (a) BUSI \texttt{benign/benign (356).png} with \texttt{benign (356)\_mask.png}; (b) BUS-BRA \texttt{Images/bus\_0553-l.png} with \texttt{Masks/mask\_0553-l.png}; (c) BUS-BRA \texttt{Images/bus\_0354-s.png} with \texttt{Masks/mask\_0354-s.png}; (d) BUSI \texttt{benign/benign (54).png} with \texttt{benign (54)\_mask.png} and \texttt{benign (54)\_mask\_1.png}; (e) BUSI \texttt{benign/benign (60).png} with \texttt{benign (60)\_mask.png}.
Fig.~\ref{fig:architecture}: BUSI \texttt{benign/benign (340).png} with \texttt{benign (340)\_mask.png}.
Figs.~\ref{fig:qual-BUSI} and~\ref{fig:busi-attention}, rows 1--5: BUSI \texttt{malignant/malignant (68).png}, \texttt{benign/benign (147).png}, \texttt{benign/benign (397).png}, \texttt{malignant/malignant (128).png}, and \texttt{malignant/malignant (129).png}; the reference contours in Fig.~\ref{fig:qual-BUSI} come from the corresponding \texttt{\_mask.png} files.
Fig.~\ref{fig:qual-BUS-BRA}, rows 1--5: BUS-BRA \texttt{Images/bus\_0102-r.png}, \texttt{Images/bus\_0251-r.png}, \texttt{Images/bus\_0185-l.png}, \texttt{Images/bus\_0535-r.png}, and \texttt{Images/bus\_0175-l.png}, with the corresponding reference masks \texttt{Masks/mask\_0102-r.png}, \texttt{Masks/mask\_0251-r.png}, \texttt{Masks/mask\_0185-l.png}, \texttt{Masks/mask\_0535-r.png}, and \texttt{Masks/mask\_0175-l.png}.

\subsection*{Ethics Statement}
This study analyzes previously released, anonymized datasets and does not report new participant recruitment. For BUSI, the Baheya Hospital Research Ethics Committee approved the project for which the dataset was collected (approval no.~Cairo~5.02.2018), agreed to the public release of the dataset, and waived patient consent for publication; the accompanying consent statement notes that the images contain no identifiable information. These documents are included in the supplementary material of the BUSI data article~\citep{aldhabyani2020busi}. BUS-BRA is distributed by its authors as a dataset of anonymized images~\citep{busbrarecord}. Neither dataset contains photographs of identifiable people.
\bibliography{references}
\end{document}